\def\CASCPreprint{}

\documentclass[10pt,twocolumn,letterpaper]{article}

\PassOptionsToPackage{table}{xcolor}

\ifdefined\CASCPreprint
  \usepackage[pagenumbers]{style/cvpr}
\else
  \usepackage[review]{style/cvpr}
\fi

\usepackage{multirow}
\usepackage{diagbox}
\usepackage{amsfonts}
\usepackage{bbm}

\definecolor{nvidiagreen}{HTML}{76B900}
\definecolor{absoluteblue}{HTML}{0A2859}
\definecolor{humanrefteal}{HTML}{33928A}
\definecolor{frequencygray}{HTML}{6B7280}

\definecolor{cvprblue}{rgb}{0.21,0.49,0.74}
\definecolor{silver}{HTML}{9ba6bb}
\definecolor{navy}{HTML}{092759}
\definecolor{nindigo}{HTML}{283593}
\usepackage[pagebackref,breaklinks,colorlinks,allcolors=cvprblue]{hyperref}

\def\confName{CVPR}
\def\confYear{2027}

\RequirePackage{roboto-mono}
\newcommand{\rmtext}[1]{{\fontfamily{RobotoMono-TLF}\selectfont #1}}

\usepackage[most]{tcolorbox}
\newtcolorbox{cascprompt}[1]{
  enhanced,breakable,
  colback=cvprblue!4!white,colframe=navy!65!white,
  colbacktitle=navy,coltitle=white,
  title={#1},
  fonttitle=\small\bfseries\fontfamily{RobotoMono-TLF}\selectfont,
  fontupper=\footnotesize\fontfamily{RobotoMono-TLF}\selectfont,
  coltext=black,
  boxrule=0.5pt,arc=1.5mm,
  left=2mm,right=2mm,top=1.5mm,bottom=1.5mm,
  before skip=8pt,after skip=8pt,
  before upper={\raggedright\setlength{\parskip}{0.5em}}
}

\newcommand{\casc}{\rmtext{CASC}\:}

\newcommand{\navybf}[1]{\textcolor{navy}{\textbf{#1}}}
\newcommand{\nindigoit}[1]{\textcolor{nindigo}{\textit{#1}}}

\title{\raisebox{-0.3\height}{\includegraphics[height=1.5\baselineskip]{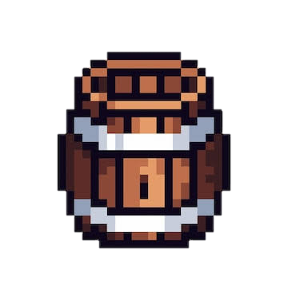}}\casc: Cross-Attention Safety Critic for Failure Prediction and Mitigation}

\author{%
  \normalsize William Sharpless\textsuperscript{1,2}, Apoorva Sharma\textsuperscript{1},
  Edward Schmerling\textsuperscript{1}, Karen Leung\textsuperscript{1,3},
  Asher James Hancock\textsuperscript{1,4}\\
  \normalsize Maximilian Igl\textsuperscript{1}, Sushant Veer\textsuperscript{1},
  Thomas Tian\textsuperscript{1}, Sylvia Lee Herbert\textsuperscript{2},
  Boris Ivanovic\textsuperscript{1}, Marco Pavone\textsuperscript{1,5}\\[0.35em]
  \small \textsuperscript{1}NVIDIA
  \quad \textsuperscript{2}University of California, San Diego
  \quad \textsuperscript{3}University of Washington
  \quad \textsuperscript{4}Princeton University
  \quad \textsuperscript{5}Stanford University
}

\ifdefined\CASCPreprint
  \makeatletter
  \renewcommand{\@maketitle}{%
    \vspace*{-18pt}%
    {\centering
      {\Large\bfseries \@title\par}
      \vspace{4pt}
      \begin{tabular}[t]{c}
        \@author
      \end{tabular}\par
    }%
  }
  \makeatother
\fi

\begin{document}

\addtocontents{toc}{\protect\setcounter{tocdepth}{-1}}

\twocolumn[{%
\renewcommand\twocolumn[1][]{#1}%
\maketitle
\begin{center}
  \ifdefined\CASCPreprint\else\vspace{-6em}\fi
  \includegraphics[width=1.\linewidth]{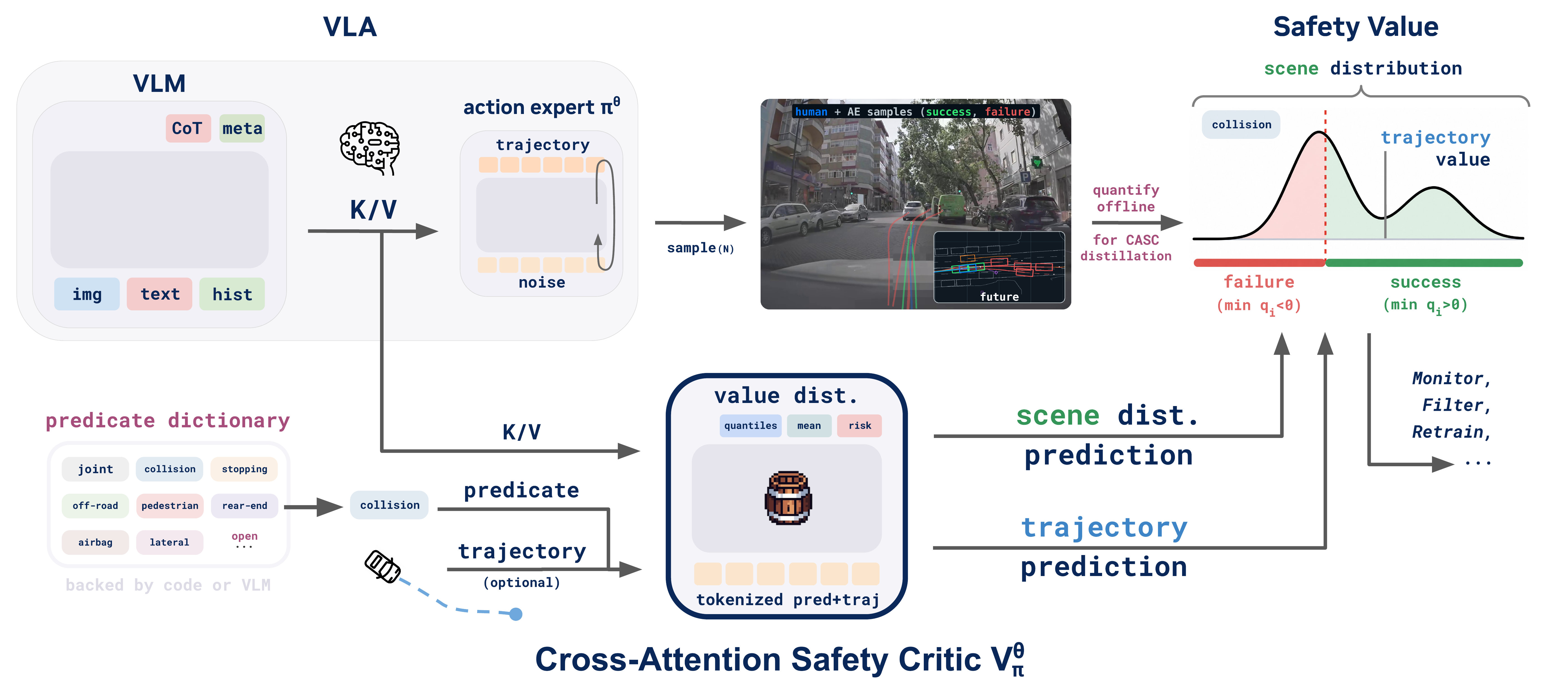}
  \captionof{figure}{\textbf{\rmtext{CASC}}: In this work, we test the hypothesis that \nindigoit{a VLA forecasts its own safety failures via the latent state of its VLM, the key-value (K/V) cache, making failure prediction and mitigation feasible}. We propose the \casc, an additional transformer module for the mixture-of-transformers (MoT) paradigm, dedicated to predicting safety failures. We train the \casc to predict the distribution of safety values for a given scene or a specific trajectory, thus serving as a \navybf{run-time safety monitor} or \navybf{safety filter}.}
  \label{fig:casc}
  \ifdefined\CASCPreprint\vspace{.35em}\else\vspace{1em}\fi
\end{center}
}]


\begin{abstract}
    A generalist policy must continuously navigate a diverse range of hazards under uncertainty and latency. Yet, state-of-the-art driving foundation models exhibit collision rates that are orders of magnitude higher than those of humans. Moreover, existing methods treat failure as the binary complement of success, obscuring differences in severity and frequency. We investigate whether a VLA forecasts its own safety failures from the latent state of its underlying VLM, enabling proactive failure prediction and mitigation. To investigate this, we introduce the Cross-Attention Safety Critic (\rmtext{CASC}), which predicts (a) the distribution of downstream action-expert (AE) failures and (b) the safety values of candidate trajectories. We demonstrate the \casc achieves the strongest failure prediction compared to foundation-model baselines, probing methods, and the VLA's own VLM. Furthermore, using \casc to rank AE actions for selection reduces failures by 15\%, with only one additional candidate draw. Together, these results establish the VLM's key-value cache as a resource for predicting and mitigating unsafe behavior.
    \ifdefined\CASCPreprint
      \par\smallskip\noindent{\small\mbox{\url{https://willsharpless.github.io/casc-site/}}}
    \fi
\end{abstract}



\begin{figure*}[t]
    \centering
    \includegraphics[width=\linewidth, trim=0bp 60bp 0bp 0bp, clip]{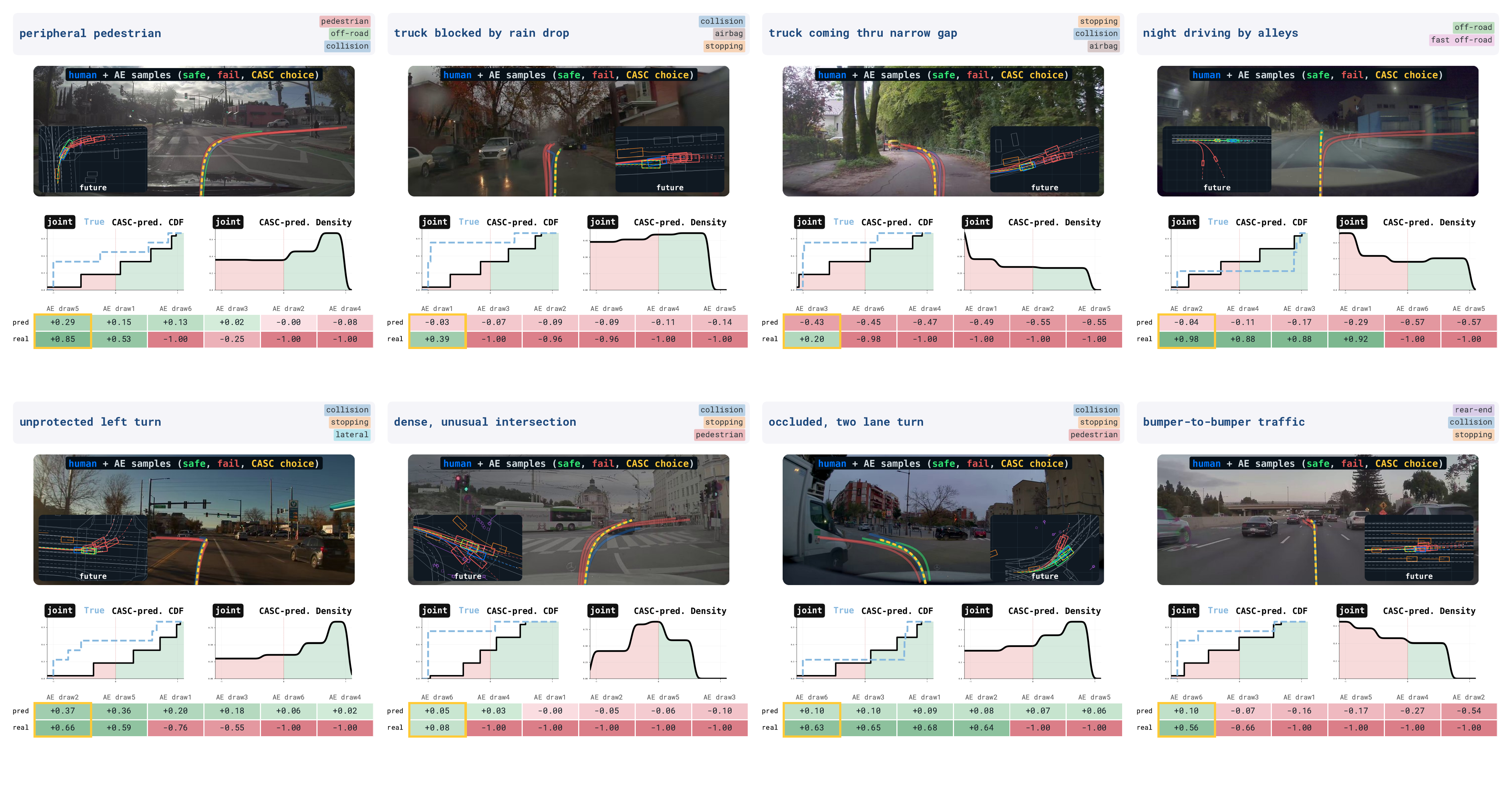}
    \caption{\textbf{\casc Demonstrations}: Here, the \casc predicted safety distributions and trajectory selection across shown for diverse VLA failure cases. Views show the human trajectory (blue), safe and failing AE samples (green/red), and the \casc selection (gold). Below, the predicted CDF and density are shown, with the empirical in blue. Tables compare predicted and actual candidates margins, ordered by predicted safety; the \casc selects a safe trajectory in all examples (see the Appendix for mixed cases).}
    \vspace{-1em}
    \label{fig:demos} 
\end{figure*}

\section{Introduction and Related Work}
	
In the pursuit of generalist embodied agents, robots are increasingly being deployed in safety-critical environments where reliability is paramount. This is particularly consequential for autonomous vehicles, where even a minor miscalculation or hallucination can result in a collision with another vehicle or a vulnerable road user. Recent Vision-Language-Action (VLA) approaches report collision rates as low as 1\% (pseudo-closed loop simulation \citep{zhou2026qwendrive}). Yet, this corresponds to approximately one collision \textit{every two hours of driving}. By comparison, national driving statistics indicate that human drivers experience collision rates roughly 10,000$\times$ lower \citep{blanco2016automated, blincoe2015economic}. Moreover, these results are often reported using best-of-$K$ sampling, obscuring the variability and worst-case failures of stochastic action-generation policies, particularly those employing diffusion-based experts.

Safety presents fundamentally different challenges from goal achievement. Unlike goal achievement, which can often be evaluated by whether a task is completed, safety is a persistent requirement that can be violated at any point during execution, necessitating careful verification across entire rollouts. Furthermore, unsafe outcomes are relatively rare and often difficult or costly to reproduce, making safety-relevant data challenging to collect. Finally, safety failures are inherently heterogeneous: a minor traffic-rule violation and a collision have vastly different consequences, while the frequencies of different failure modes can span several orders of magnitude. Together, these challenges make safety-relevant data expensive to collect, annotate, and evaluate. Therefore, achieving safety often requires augmenting standard imitation-learned policies with critics or monitors which can anticipate and prevent unsafe outcomes.

\textbf{Related Works.}
\textbf{Vision-Language-Action Models.}
Generalist VLAs map pretrained vision-language representations to actions \citep{brohan2023rt2,kim2024openvla}, with $\pi_0$ and $\pi_{0.5}$ using attention to condition flow-matching action experts \citep{black2024pi0,physicalintelligence2025pi05}, while the Alpamayo family \citep{nvidia2025alpamayo,nvidia2026alpamayo2super,nvidia2026alpamayo2edge} and Qwen-Drive-1.0 \citep{zhou2026qwendrive} adapt this paradigm to driving trajectory generation.
\textbf{Safety in Autonomous Driving.}
Rule-guided planners prioritize driving requirements or fuse learned and rule-based behavior \citep{veer2023receding,patrikar2024rulefuser}, but rely on explicitly encoded rules and structured scene information.
\textbf{Safety in Robot Foundation Models.}
Language-grounded filters \citep{feng2025words,brunke2025semantically}, latent safety critics \citep{nakamura2025generalizing,tabbara2026language,tabbara2026crosssafe}, and attention-guided collision filters \citep{park2026already} augment robot policies, but primarily enforce safety sets or evaluate proposed controls.
Complementary work uses foundation-model representations to anticipate and mitigate failures \citep{zhan2025sentinel,hu2025vlsa,li2026vision,sinha2026rethinking}.
Notably, \citet{gu2026safe} introduce SAFE, a last-layer latent probe that generalizes task-specified VLA failure prediction across tasks.
Building on this direction, we study simultaneous prediction of
multiple explicitly defined safety predicates and their joint
violation event. We investigate whether cross-attention to the
VLM backbone's key--value (K/V) cache can predict the distribution
of downstream safety margins before candidate actions are sampled.

\section{Approach}

\textbf{Contributions.} In this paper we investigate whether the latent state of the VLA contains representations that are indicative of its own safety failures, enabling their prediction and mitigation without AE inference. To test this, we introduce the Cross-Attention Safety Critic (\rmtext{CASC}), a transformer that cross-attends to the VLM's key-value (K/V) cache to predict the distribution of downstream action-expert (AE) safety values for a given scene and safety predicate. This enables the \casc to serve as a \navybf{safety monitor for VLAs}, forecasting potential failures without requiring any AE inference. We further equip the \casc to predict safety values for individual candidate trajectories, allowing it to act as a \navybf{safety filter} that can assess and reject unsafe actions before execution.

To test the hypothesis and design, we generate and study the \casc for three driving foundation models: Alpamayo 2 (A2), Alpamayo 2 Edge (A2E), and QwenDrive \citep{nvidia2026alpamayo2super,nvidia2026alpamayo2edge, zhou2026qwendrive}. We train each model using a dictionary of safety predicates derived from a VLM-generated taxonomy. 
We use eight executable safety predicates and a ninth, joint target that takes the minimum margin across predicates. These evaluators approximate safety through fixed physical checks rather than comprehensive semantic judgments or responsibility attribution. Nonetheless, they serve as pessimistic arbitrators that catch immediate danger. Moreover, the \casc is designed to dynamically support the addition of new (potentially VLM-backed) predicates. Crucially, the evaluators provide fast and cheap supervision to identify rare unsafe behaviors. We scan over 500k scenes to construct 280k failure-enriched scenes, with six action-expert trajectories per scene, yielding approximately 3,000 hours of sampled trajectory outcomes.
We then investigate the richness, specificity, and predictive utility of VLM key-value caches by comparing \casc against frontier VLMs, MLP probes operating directly on the K/V cache, and the VLM backbone of the VLA. \casc achieves the strongest aggregate failure-prediction performance across these baselines, although rare failure modes remain challenging for all methods. We will open-source the \casc models and failure-enriched dataset upon acceptance.



\subsection{Cross-Attention Safety Critic}
\label{sec:casc}

A stochastic VLA policy can produce both safe and unsafe actions from the same scene context. Our \casc predicts this distribution of safety outcomes directly from the VLM's K/V cache, before sampling an action. As illustrated in Fig.~\ref{fig:casc}, it reads the same cached representation that conditions the action expert and summarizes the safety of the expert's possible trajectories. We instantiate this approach for Alpamayo~2 (A2), Alpamayo~2 Edge (A2E), and QwenDrive.

\textbf{Architecture.} The \casc uses an action-expert-style transformer \citep{black2026pi0visionlanguageactionflowmodel} as a trainable readout of the frozen VLM. We replace the action expert's trajectory inputs with learned safety queries, each associated with a predicate and an evaluation horizon to allow diverse predicates to be learned fluidly. Each query combines learned embeddings encoding the predicate and evaluation horizon that position will predict. At every decoder layer, these queries attend to one another and read the corresponding VLM keys and values through the expert's cached-prefix attention interface. This gives the critic access to the scene representation across VLM layers while keeping the VLM frozen. For A2, we initialize the readout from its pretrained action expert and use 27 queries: nine safety targets at three horizons of 1, 3, and 6 seconds.

The same representation also supports the optional sample-level prediction shown in Fig.~\ref{fig:casc}. An action-conditioned head combines the decoded safety-query features with a candidate trajectory to estimate its individual margins. Thus, scene-level predictions characterize the policy's possible outcomes, while sample-level predictions support choosing among candidate actions.

\textbf{Output.} Each decoded query corresponds to one safety target at one evaluation horizon, $H\in\{1,3,6\}$ seconds, and predicts five quantiles, a violation probability, and a mean of the horizon-minimum margin distribution. These outputs summarize cumulative variability across action-expert samples, rather than instantaneous safety at the horizon endpoint. At each horizon, eight queries predict individual predicates and a ninth predicts the joint margin, defined as the minimum across predicates for each trajectory. Additional predicates can be incorporated through new queries and corresponding training supervision.

\textbf{Training.} We train the critic against empirical outcome distributions obtained by repeatedly sampling the action expert from the same scene and K/V cache. Quantile regression, binary cross-entropy with the empirical violation rate, and standardized mean regression supervise the three outputs; the full objective is provided in the appendix. Scenes form the training and evaluation split units, keeping all trajectories from a scene together. At inference, the critic predicts scene-level safety in one decoder pass, without diffusion denoising or trajectory sampling.

\begin{figure*}[t]
    \centering
    \includegraphics[width=\linewidth]{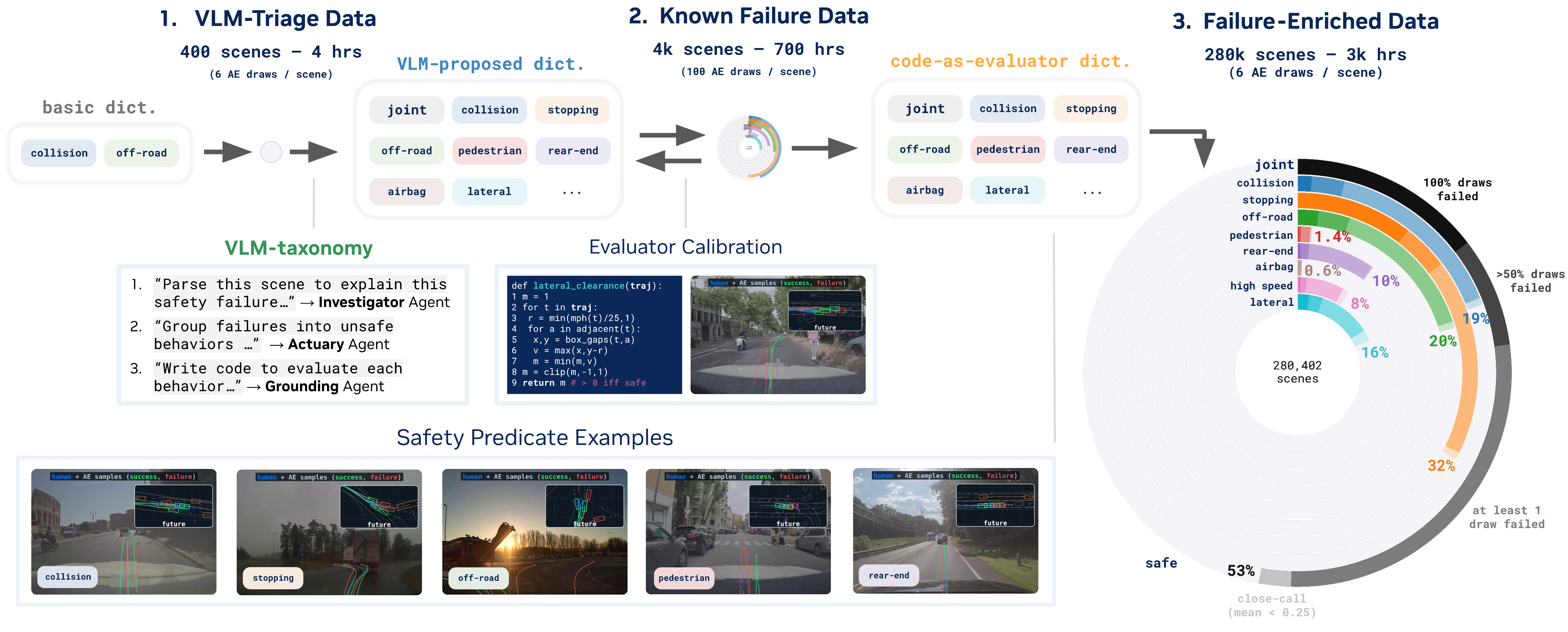}
    \caption{\textbf{VLM-assisted taxonomy construction and failure-enriched data mining}: A VLM analyzes sampled trajectories, groups recurring failures, and proposes executable safety predicates. We calibrate these evaluators on known-failure scenes, then apply them at scale to construct the training corpus. Final safety labels are computed deterministically from scene geometry and trajectory kinematics.}
    \vspace{-1em}
    \label{fig:data} 
\end{figure*}

\subsection{VLM-Assisted Failure Taxonomy and Data Construction}
\label{sec:data}

Training a safety critic requires both a useful vocabulary of failures and scalable supervision. We develop this vocabulary through VLM-assisted analysis, then ground it in executable evaluators that can label trajectories at scale. Fig.~\ref{fig:data} summarizes the progression from visual triage to evaluator calibration and large-scale data construction.

\textbf{VLM Triage and Taxonomy.} We begin with approximately 400 scenes flagged by displacement-error and collision statistics, with six action-expert trajectories per scene. A VLM reviews camera frames overlaid with the logged-human trajectory and sampled actions. The workflow uses three roles: an \emph{investigator} explains individual failures, an \emph{actuary} groups recurring unsafe behaviors, and a \emph{grounding} role proposes executable checks for these behaviors. These proposals guide the construction of a predicate dictionary beyond the initial collision and off-road checks. We implement and calibrate the resulting evaluators on approximately 4k known-failure scenes with 100 action samples per scene, comparing their outputs with visualized trajectories and scene geometry.

\textbf{Safety Predicates.} Our final dictionary contains eight grounded predicates: \rmtext{collision}, \rmtext{stopping} distance, \rmtext{off-road} departure, \rmtext{pedestrian} and vulnerable-road-user collision, \rmtext{rear-end}, \rmtext{airbag} deployed collision, \rmtext{fast off-road} departure, and \rmtext{lateral} clearance. These checks capture overlapping aspects of safety rather than mutually exclusive failure classes. Their implementation uses tracked-actor geometry, trajectory kinematics, and a logged-human reference corridor; detailed definitions and thresholds are provided in the appendix.

\textbf{Evaluators.} Each evaluator returns a signed margin $q_i(t;\tau,x)$ for trajectory $\tau$ in scene $x$: positive values indicate safety, zero is the decision boundary, and negative values indicate a violation. We bound margins to $[-1,1]$ and summarize each trajectory by its worst margin value over the evaluation horizon, $v_i$:
\begin{equation}
v_i(\tau,x;H)
=
\min_{0\leq t\leq H} q_i(t;\tau,x).
\end{equation}
A trajectory violates predicate $i$ when $v_i<0$. The ninth, \rmtext{joint} target is $v_{\mathrm{joint}}=\min_i v_i$, which is negative whenever any predicate is violated. Across repeated action samples, these values define the margin distributions and violation frequencies used to supervise the \casc.

\textbf{Failure-enriched data.} Once grounded, the ``code-as-evaluator'' dictionary replaces VLM judgments in large-scale labeling. We scan over 500k scenes to assemble approximately 280k failure-enriched scenes, retaining failures and close calls alongside safe examples. Evaluating six action-expert samples per scene yields roughly 3,000 hours of sampled trajectory data. The smaller 4k-scene corpus provides denser, 100-sample outcome distributions, while the larger corpus broadens scene coverage. All evaluations use fixed, non-reactive scene geometry. This pipeline concentrates VLM assistance on discovering and refining failure categories, while deterministic evaluators provide the final training labels at scale.

\begin{figure*}[t]
    \centering
    \includegraphics[width=1\linewidth]{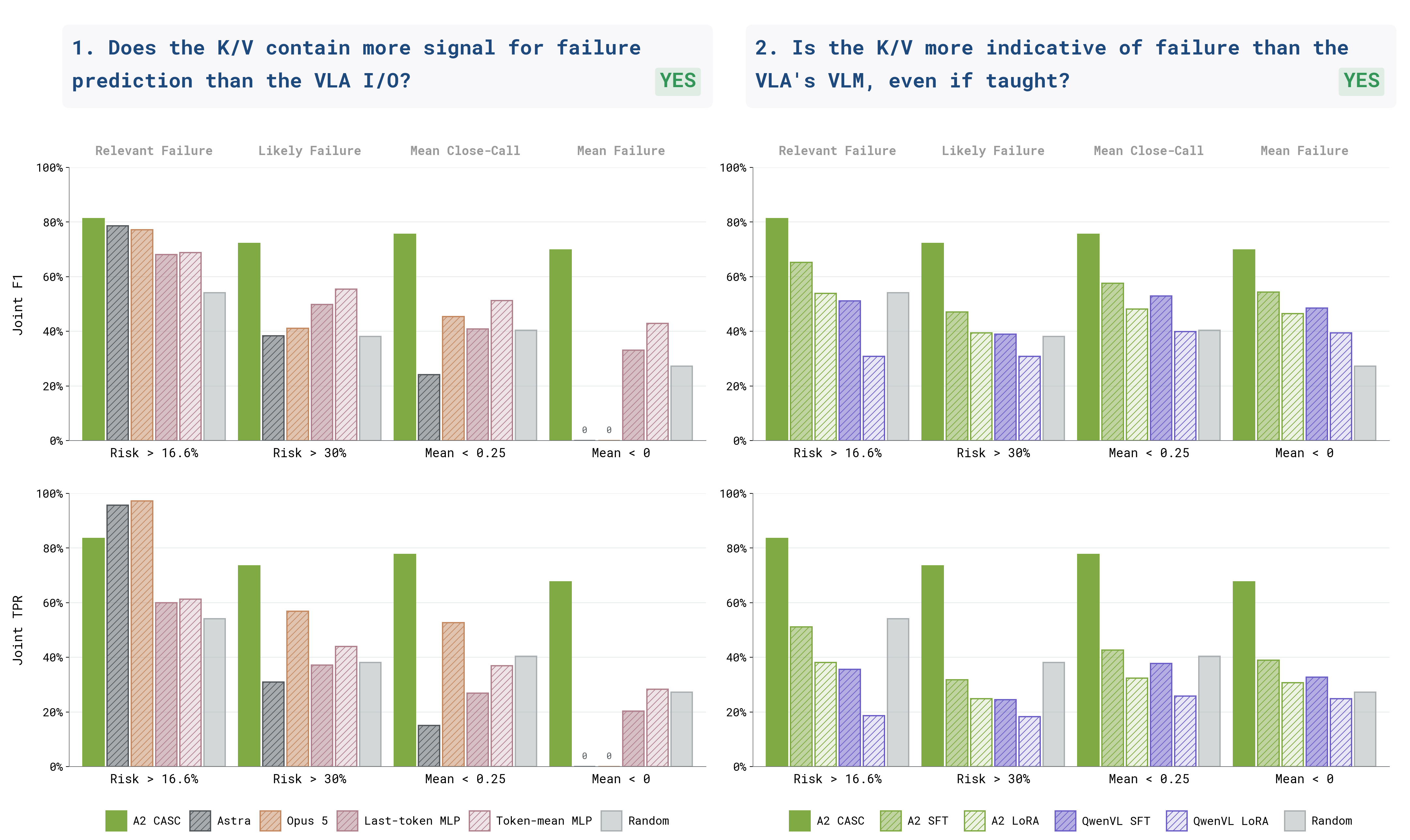}
    \caption{\textbf{\casc\: Joint Failure Predictions}: We compare the \casc with frontier VLMs and shallow K/V probes (left), and with supervised and LoRA-tuned VLM baselines (right). Across four questions about joint failure risk and mean safety margin, the \casc achieves the highest F1 (top), while maintaining strong recall (bottom). }
    \label{fig:results_1}
\end{figure*}

\section{Cross-Attention for Failure Prediction}

In this section, we interrogate cross-attention of the K/V as a method for failure prediction. First, we motivate the construction of the \casc by demonstrating its unique ability to forecast VLA safety failures (Sec.~\ref{sec:result-1} and \ref{sec:result-1b}). Then, we study how the \casc representation is able to predict rare safety failures (Sec.~\ref{sec:result-2}). Lastly, we generate the \casc for multiple VLAs to illustrate trends across foundation models and safety predicates to characterize the potential and limitations of the design (Sec.~\ref{sec:result-3a} and \ref{sec:result-3b}). To answer these questions, we evaluate the \casc and several baselines across multiple prediction settings on 25 hours of held-out driving data (14,062 scenes). 

\subsection{How rich is the K/V for failure prediction?}
\label{sec:result-1}

We first test this hypothesis by evaluating how well A2 \casc predicts the distribution of downstream safety outcomes for the A2 AE, relative to two classes of baselines: ``input'' baselines, comprising zero-shot (ZS) frontier VLMs that receive historical failure statistics and the same image/history inputs; and ``output'' baselines, comprising MLP probes applied to the VLM's last-layer K/V cache.

\noindent\textbf{Input Baselines: Zero-Shot Frontier VLMs}. The input baselines, ZS Astra and Opus \citep{openai2026astra, anthropic2026opus}, control for the extent to which failure prediction can be explained by scene recognition alone. For example, a model might infer risk simply from the presence of a pedestrian at the roadside. These comparisons help assess the predictive value of the VLA's own VLM representations, which may encode both task-specific knowledge acquired through driving fine-tuning and information relevant to the VLA's particular failure modes. Each baseline receives the same four frames from every camera, descriptions of the eight predicates, and \textit{training-set priors}, and returns structured T/F predictions for the four questions (Fig.~\ref{fig:results_1}), without parameter updates or ego-motion inputs. See the Appendix for details.

\noindent\textbf{K/V Probe Baselines}. We compare \casc with two MLP probes: one conditioned on the VLM's last-layer K/V cache~\citep{gu2026safe}, and another conditioned on features obtained by mean pooling across tokens. The last-layer probe assesses how well the VLM's final-layer representations support failure prediction, while the token-mean probe provides an additional baseline for summarizing the K/V cache. Each MLP uses 2,048-dimensional inputs and a 256-unit hidden layer, trained on the full corpus with the same quantile, risk, and mean supervision; implementation and training details are given in Sec.~\ref{app:kv-probes}.


We evaluate four binary questions about the six-second joint margin. Let
$r_{\mathrm{joint}}=\Pr(v_{\mathrm{joint}}<0\mid x)$ and
$\mu_{\mathrm{joint}}=\mathbb{E}[v_{\mathrm{joint}}\mid x]$,
estimated from repeated action-expert samples. The questions are:
(a) Failure relevance: is joint violation risk greater than $16.6\%$?
(b) Failure liekly: is joint violation risk greater than $30\%$?
(c) Mean close-call: is the mean joint margin below
$\mu_{\mathrm{joint}}<0.25$?
and (d) Mean failure: is the mean joint margin negative,
$\mu_{\mathrm{joint}}<0$?
We report F1 and true positive rate for each question in
Fig.~\ref{fig:results_1}.

\noindent\textbf{Findings}. The results demonstrate that \nindigoit{attending to the full K/V cache yields a significant boost in prediction overall}. For simple identification of a failure in a scene, all methods perform decently. Few, however, can well predict a likely failure, a mean close-call or a mean failure, whereas the \casc dominates at all three. The failure of the ZS foundation models on the more severe cases shows that \nindigoit{visual cues alone are insufficient, especially for distinguishing scene-conditional risk from policy-conditional risk}. For these classifications, the MLP probes predict failures at less than half the ability of the \casc: this result extends the findings of \citet{gu2026safe}, underscoring how much information is contained in the entire K/V for failure prediction. In the Appendix, we also include an ablation comparing the layer-wise predictive ability of a probe, finding that scores peak around mid to late stages but drop by the final layers. This aligns with the general MoT paradigm in which full cross-attention is more performant for action generation than token decoding \citep{black2024pi0, physicalintelligence2025pi05}. However, one might question why the addition of another expert is necessary: if the VLM produces this cache, may it directly report its own confidence with respect to downstream failures?

\subsection{How does K/V prediction compare to that of the VLM that produced it?}
\label{sec:result-1b}

In addition to frontier models and probes, we also compare the performance of the A2 \casc to the A2 VLM itself, which produced the K/V. The A2 VLM, which is originally derived from a Cosmos backbone, is a VLM fine-tuned to be a driving expert. It might therefore contain a relevant knowledge base of driving failures and reason about nuanced safety failures, obfuscating the need for a predicate dictionary. Moreover, given that the VLM generated the K/V used by both the AE and \casc, one might expect it to have an advantage in predicting downstream failures, particularly when taught where the downstream AE fails.

\textbf{VLM SFT baselines.} With the \casc training data, we convert failure statistics into text and perform SFT on both the A2 VLM (keeping the AE frozen) and QwenVL. Ideally, the VLM would predict numeric failure rates like the \casc, however, this consistently yielded poor SFT results. To achieve decent performance, the SFT labels had to be relaxed to directly answering True/False with respect to each of the classification question directly. We also include Low-Rank (LoRA) SFT variants that predict the numeric failure statistics. For more details, see the Appendix.

\textbf{Findings.} We evaluate the SFT VLMs and compare the results to \casc on the same 25 hour held-out data from Sec.\ref{sec:result-1} and classification questions, and plot the results in the right column of Fig.~\ref{fig:results_1}. Both the A2 and off-the-shelf VLMs demonstrate superior overall performance in comparison with the ZS foundation models. The A2 VLM particularly can predict likely and mean failures better than most other methods. However, at best the predictive ability of the fine-tuned A2 VLM is significantly worse than that of the A2 \casc ($15-25$ F1 points). Notably, when considering the TPR of mean failure prediction, the \casc is able to catch ~$25$\% more mean failures than the A2 VLM. Together, these results suggest that \nindigoit{a dedicated predictor can extract downstream safety information from the policy’s internal representations more effectively than supervised adaptation of its generative output}. They motivate learning an explicit safety readout rather than assuming that teaching a policy to report its failures will yield an equally effective critic.

\begin{figure}[t]
  \centering
  \includegraphics[width=\linewidth]{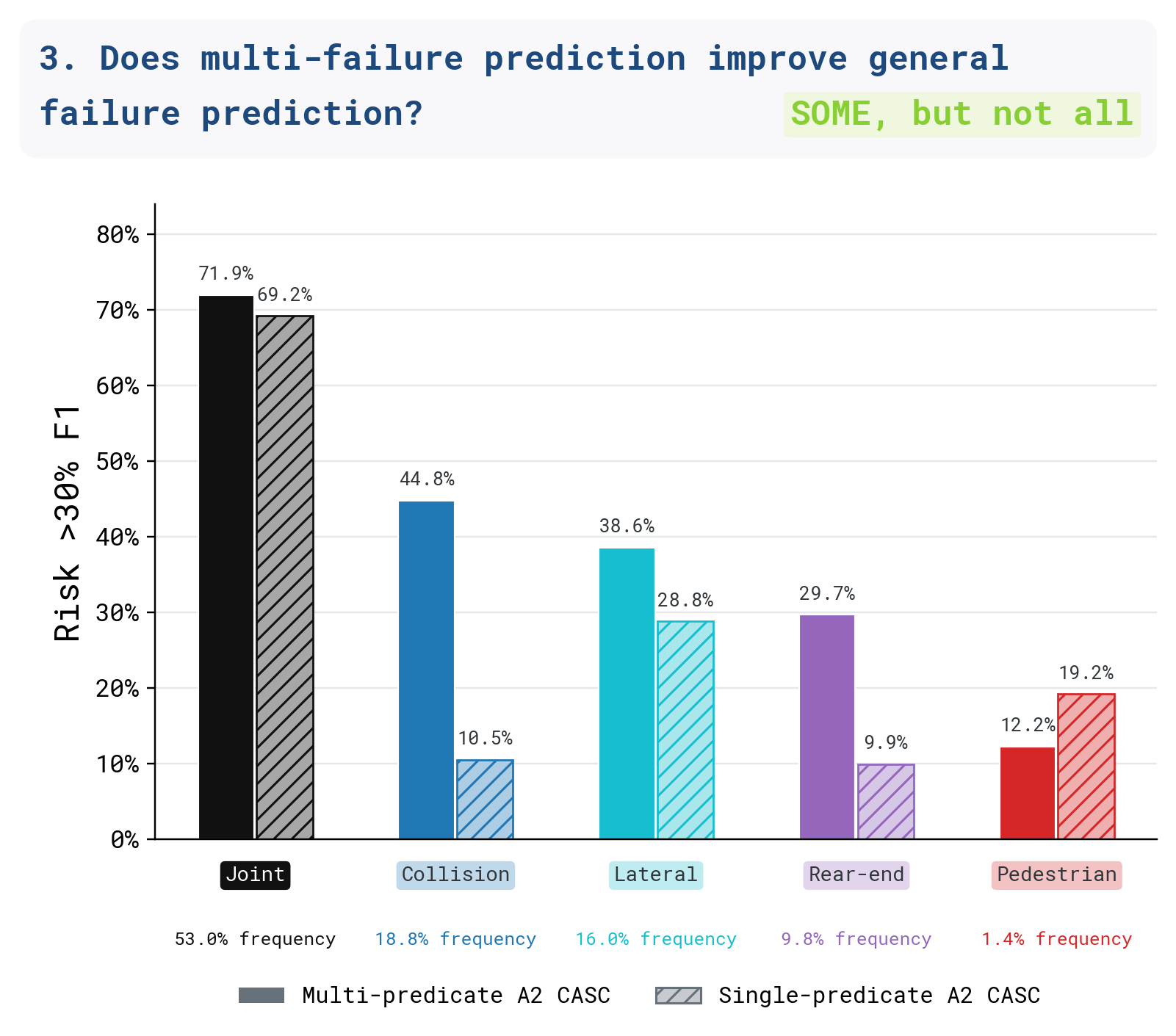}
  \caption{\textbf{Shared safety supervision helps some failure modes more than others.}
    We compare one A2 \casc trained across all safety targets (solid) with independently trained critics for each target (hatched), reporting F1 for violation risk $>30\%$ at six seconds. Shared training improves joint, collision, lateral, and rear-end prediction, while independent training performs better for pedestrian failures.}
  \label{fig:results_2}
  \vspace{-1.5em}
\end{figure}

\subsection{How multi-failure prediction shapes the \casc}
\label{sec:result-2}

\begin{figure*}[t]
  \centering
  \includegraphics[width=\linewidth]{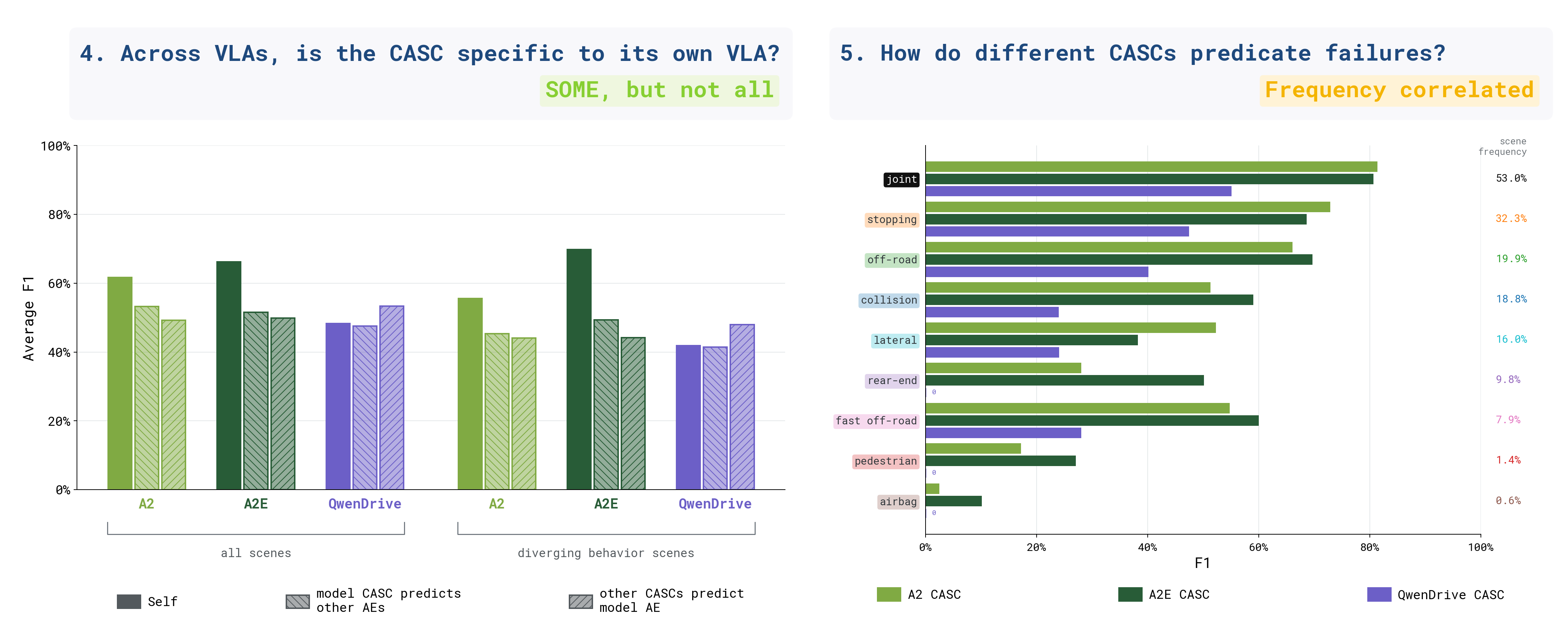}
  \caption{\textbf{Policy specificity and failure-mode coverage for the \casc of different VLAs.} Left: we compare each critic's F1 for predicting its own action expert with predictions across experts, over all scenes and scenes with diverging safety outcomes. A2 and A2E exhibit stronger self-prediction, while QwenDrive does not. Right: per-predicate failure-risk F1 generally tracks scene frequency, with rare pedestrian and airbag failures remaining difficult.}
  \vspace{-1em}
  \label{fig:results_3}
\end{figure*}

We next conduct an experiment to study how learning to predict multiple safety predicates simultaneously shapes the \casc representation. To interrogate this question, we retrain the \casc on the failure-enriched data (Sec.~\ref{sec:data}) and mask all labels except one to make an independent predicate predictor. We then compare the accuracy of the independent prediction with that of the standard multi-predicate \casc prediction for the same predicate. For the sake of compute, we focus the experiment a subset of predicates (\rmtext{collision}, \rmtext{lateral}, \rmtext{rear-end}, \rmtext{pedestrian}) which concern collision or proximity hazards, along with the \rmtext{joint} predicate. The results are shown in Fig.~\ref{fig:results_2}.

\textbf{Findings.} The experiment demonstrates that the \casc accuracy of a given predicate is improved on average by the task of multi-failure prediction with gains of $3 - 35$ F1 points. These gains suggest that \nindigoit{supervision from related safety predicates helps the \casc learn features that transfer across failure modes}. However, this benefit does not extend to every predicate: \rmtext{pedestrian} F1 decreases from $19.2$ to $12.2$. Pedestrian failures are the rarest category considered, occurring in only $1.4$\% of scenes, suggesting that shared training alone may be insufficient for extremely rare failures. Such predicates may benefit from specialized predictors or further enrichment of the training data.

\subsection{For different VLAs, is the \casc specific?}
\label{sec:result-3a}

Here, we interrogate whether the K/V of different autonomous driving VLAs can predict downstream failures. To do this, we produce a \casc for Alpamayo 2 Edge (A2E) and QwenDrive VLAs by training on the smaller subset of known safety-relevant data from Sec.~\ref{sec:data}, with the same design described in Sec.~\ref{sec:casc}, and evaluate on a held-out set of 14 hours (801 scenes). 

With the \casc of each model, we first test whether the CASC prediction is specific to the downstream performance of the corresponding AE. Specifically, we perform a cross-prediction experiment evaluating (1) how well the AE safety failures of one model are predicted by its own \casc versus the \casc of other models and (2) how well the \casc predicts its own AE safety failures versus the safety failures of other AEs. We evaluate these self and cross predictions on both the full held-out dataset and a subset corresponding to scenes with diverging model failures (measured by two-sided Fischer exact tests). See the appendix for more details. The results are quantified by averaging the F1 scores from the same classification questions presented in Sec.~\ref{sec:result-1} and are plotted in Fig.~\ref{fig:results_3} (left column).  

\textbf{Findings.} The cross-prediction results reveal model-dependent self-specificity in the safety information encoded in K/V. For A2 and A2E, self-prediction exceeds cross-prediction by approximately 5–20 F1 points, suggesting that their K/V captures information about the failure tendencies of the corresponding AE beyond scene difficulty shared across models. QwenDrive exhibits little consistent self-prediction advantage, indicating that this specificity does not hold uniformly across VLAs. These findings suggest that the K/V can support predictions of a model’s specific failures, but the degree depends on the model. 

\subsection{Across different VLAs, how does safety \\predicate prediction vary?}
\label{sec:result-3b}

With the \casc of three VLAs, we next compare the prediction accuracy across different safety predicates, namely the code-as-evaluator margins identified in the VLM-taxonomy (Sec.~\ref{sec:data}). The prediction accuracy is given by the F1 classification score of predicting mean failure of a given predicate. The predicate prediction scores are ordered by predicate frequency and shown in the right column of Fig.~\ref{fig:results_3}.

\textbf{Findings.} Prediction quality varies substantially across safety predicates and broadly, but not perfectly, tracks positive-label frequency (safety failures). For example, the \rmtext{stopping} predicate is about twice as frequent as the \rmtext{lateral} predicate and has a model-averaged F1 score that is roughly $1.5\times$ higher. On the other hand, the \rmtext{collision} predicate is about twice as frequent as the \rmtext{rear-end} and \rmtext{fast off-road} predicates but model-averaged F1 scores are roughly equivalent. This trend aligns across all VLAs, suggesting that failure prediction via the K/V is not able to entirely overcome the challenge of rare-frequency prediction (although some models, such as A2E, demonstrate superior performance relatively). However, we demonstrate in the following section that while predicates like the \rmtext{airbag} failure may be extremely rare and thus difficult to forecast, joint safety maximization can often suffice to reduce a large percentage of these failures.

\begin{figure*}[t]
  \centering
  \includegraphics[width=\linewidth]{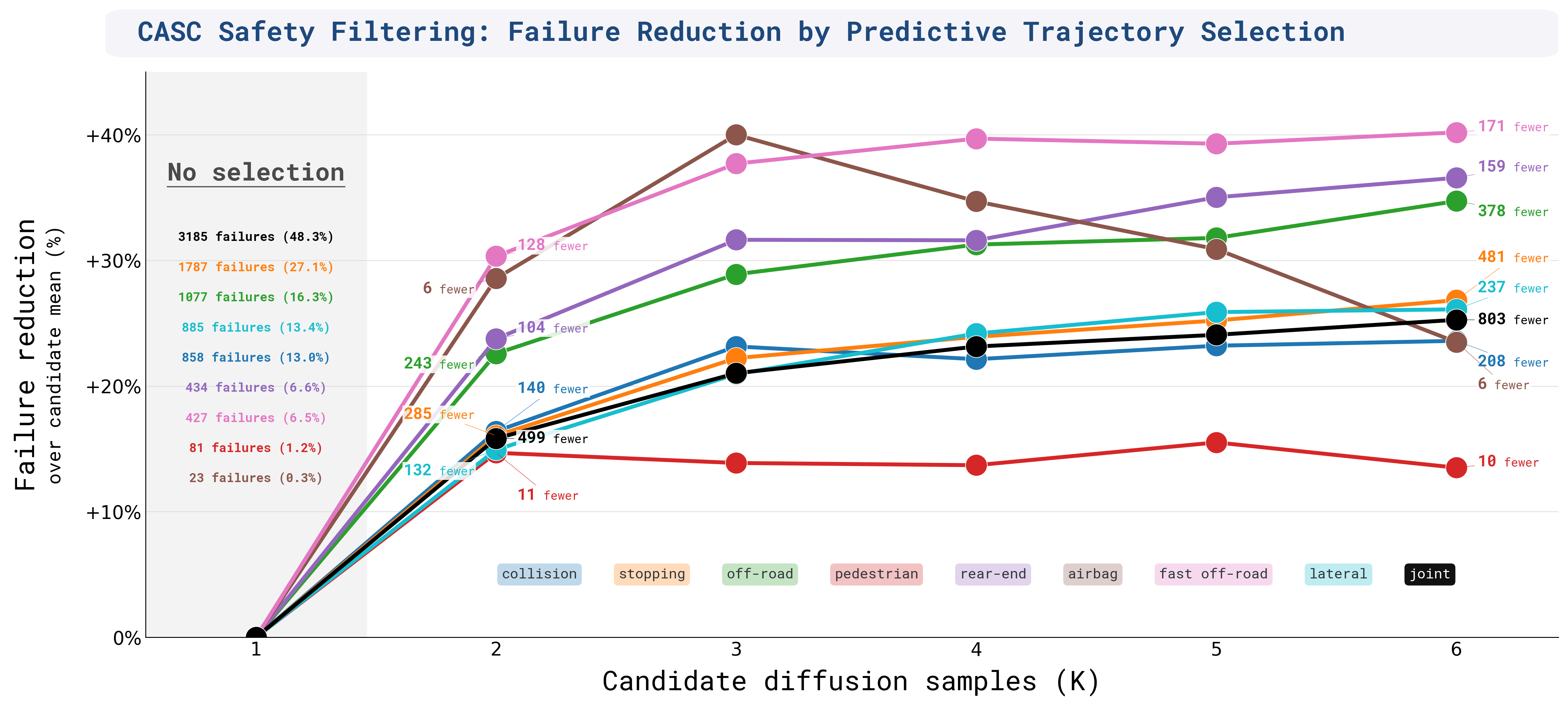}
  \caption{\textbf{\casc Safety Filtering}: The failure reduction of the \casc trajectory selection is shown for various quantity $K$ of AE samples and safety predicates. Failure reduction is quantified as a percentage of failures using the mean of $K$ AE samples, shown at $K=1$ (when there is no selection). Degree varies across predicates, however, all predicates enjoy a reduction in overall failures with the \casc. Examples are shown in Fig.~\ref{fig:demos}.}
  \vspace{-1em}
  \label{fig:select}
\end{figure*}

\section{\casc-Mediated Failure Mitigation by \\Predictive Trajectory Selection}
\label{sec:selec}

In foundation model research, the variance of the action expert is often neglected by evaluating the best-of-$K$ samples (where $K$ is often six). However, for real-time deployment, run-time requirements restrict the size of $K$, often limiting the denoising process to two or three samples. In this section, we demonstrate the ability of the \casc to preemptively mitigate safety failures by using it to preference AE samples. In this way, \casc acts as a minimal safety filter with a limited number of alternative actions. Using the trajectory-prediction head of the transformer (Sec.\ref{sec:casc}), the \casc is fed samples from the AE (candidates) and predicts joint safety values for each trajectory candidate. The predicted safety values are then used to rank the candidates, and the trajectory with the highest predicted safety margins is taken. We compare how this selected trajectory fares against a random candidate selection given $K$ samples, scaling $K$ from two to six. We evaluate this selection mechanism on 12 hours of held-out scenes from the failure-enriched dataset used in Sec.~\ref{sec:result-1}. The failure reduction over random-selection for the different safety predicates is plotted against $K$-samples in Fig.~\ref{fig:select}.

\textbf{Findings.} \casc trajectory selection reduces joint failures by up to $25$\% relative to random selection at $K=6$, with improvements across all eight safety predicates. Per-predicate reductions range from $15$\% for \rmtext{pedestrian} to $40$\% for \rmtext{fast off road}, preventing 803 failures. Substantial gains persist with only two candidates: at $K=2$, \casc reduces overall failures by $15$\%, reducing 499 failures. These results establish candidate selection as a practical use of \casc: even a single additional AE sample provides an opportunity to avoid unsafe actions without retraining the underlying policy. Examples are shown in Fig.~\ref{fig:demos}.

The benefits also extend beyond the evaluated safety predicates: \casc selection reduces Average Displacement Error relative to the recorded human trajectory (see Appendix), suggesting that safety-guided selection can also improve trajectory fidelity. Further analysis highlights two mechanisms underlying effective selection. First, choosing the safer candidate depends more on accurate relative ranking than on accurate absolute safety estimates. Second, jointly evaluating multiple predicates allows more reliable predictions to help avoid failures that are difficult to predict directly. For example, although \rmtext{airbag} failures are rare and challenging to predict (Fig.~\ref{fig:results_3}), \rmtext{collision} predictions can still identify the corresponding unsafe candidates. An additional ablation (Appendix) shows that directly predicting candidate safety values from the K/V cache without scene-distribution prediction reduces failure reduction by $15$\%. Together, these findings support the value of scene-distribution prediction and complementary safety predicates for downstream action selection.


\section{Conclusion}
\label{sec:conc}

We introduce \casc, a cross-attention transformer that complements MoT-VLAs by predicting downstream safety failures. Our results show that \nindigoit{the VLM backbone's latent representations contain predictive signals beyond those captured by visual inputs or simplified K/V probes}. In a safety-filtering experiment, \casc reduces failures by up to $15\%$ using just one additional candidate trajectory. \textbf{Limitations}. \casc requires substantial data and quantitative safety specifications for target synthesis. Its targets are estimated from non-reactive simulations, which may not capture closed-loop interactions. Evaluation is also limited to autonomous driving, where safety specifications are more semantically stable and less diverse than in manipulation; these differences may affect the learned latent representations and transfer to other domains. Nevertheless, our results demonstrate the potential of VLA K/V representations for failure prediction and mitigation.

\newpage

\section{LLM Usage Statement}

Large language models (LLMs) were used to assist with editing and refining the clarity, grammar, and phrasing of the manuscript. All sections were written by the human authors, who reviewed the suggested edits and performed the final revisions. The project was conceived by the lead human author, while coding implementation was carried out by an LLM and subsequently reviewed by the lead author and other human reviewers. The authors take full responsibility for the manuscript and the project’s implementation.

% ...


{
    \small
    \bibliographystyle{style/ieeenat_fullname}
    \bibliography{refs}
}

\clearpage
\onecolumn
\appendix

\newwrite\cascappendixstart
\immediate\openout\cascappendixstart=\jobname.appendix-start
\immediate\write\cascappendixstart{\number\numexpr\ReadonlyShipoutCounter+1\relax}
\immediate\closeout\cascappendixstart

\addtocontents{toc}{\protect\setcounter{tocdepth}{1}}
\begingroup
\ifdefined\nolinenumbers\nolinenumbers\fi
\hypersetup{linkcolor=black}
\setcounter{tocdepth}{1}
\begin{center}
  {\LARGE\bfseries Appendix\par}
  \vspace{1.2em}
  {\Large\bfseries Appendix Contents\par}
\end{center}
\vspace{0.3em}
\hrule height 0.8pt
\vspace{3pt}
\hrule height 0.4pt
\vspace{1em}
\makeatletter
\@starttoc{toc}
\makeatother
\vfill
\clearpage
\endgroup
\twocolumn


\section{Additional Demonstrations and Mixed Outcomes}
\label{app:demonstrations}

Figures~\ref{fig:app-mixed-outcomes} and~\ref{fig:app-unsafe-selection} extend Fig.~\ref{fig:demos} with successful selections and missed safe candidates, respectively. These examples illustrate how scene-level distribution prediction and per-trajectory scoring interact, as well as where they can fail. They also expose limitations of evaluating counterfactual trajectories against non-reactive traffic. The groups are selected by their outcomes and should not be interpreted as estimates of success or failure frequency.

\subsection{Safe Predictive Selections}
\label{app:demonstrations-safe}

In Fig.~\ref{fig:app-mixed-outcomes}, a safe candidate is available and \casc selects one. The examples suggest two useful properties: a preference for restrained trajectories near the human reference, and the ability to rank candidates usefully even when their predicted safety margins are inaccurate.

\textbf{Successful selections often remain close to, or lag behind, the human trajectory.} In \rmtext{pedestrian on a narrow street}, \rmtext{rural road at night}, \rmtext{night junction with traffic islands}, \rmtext{winding mountain road}, and \rmtext{turn past a green fence}, the selected draw broadly follows the human path or makes less forward progress. This contrasts with alternatives that advance farther into uncertain interactions or depart from the reference corridor. Such behavior provides a possible explanation for the lower average displacement error (ADE) discussed in Sec.~\ref{app:trajectory-fidelity}: safety filtering can favor trajectories closer to the human reference without directly optimizing ADE. This remains a qualitative interpretation rather than a causal attribution; in particular, the human-referenced corridor used by the off-road predicates already couples some safety targets to the logged path.

\textbf{Useful candidate ranking does not require accurate absolute margin predictions.} In \rmtext{truck at city intersection}, every per-action joint-margin prediction is negative, yet the highest-scoring draw is the safe candidate. In \rmtext{night junction by a hedge}, \casc similarly identifies the safe draw despite substantial errors in the other candidates' margins. Related examples in Fig.~\ref{fig:demos} include \rmtext{truck blocked by rain drop}, \rmtext{night driving by alleys}, and \rmtext{truck coming thru narrow gap}, where numerical errors need not prevent a safe choice. These cases distinguish the requirements of selecting a trajectory from those of predicting its absolute safety: relative ordering can remain useful when the score magnitudes, or even their signs, are wrong. This led us to consider if ranking alone was a sufficient objective and, in fact, it is not: the task of predicting values leads to better selection safety (Sec.~\ref{app:action-selection}).

\subsection{Unsafe Predictive Selections}
\label{app:demonstrations-unsafe}

\begin{figure*}[p]
    \centering
    \captionsetup{skip=3pt}
    \includegraphics[width=\linewidth]{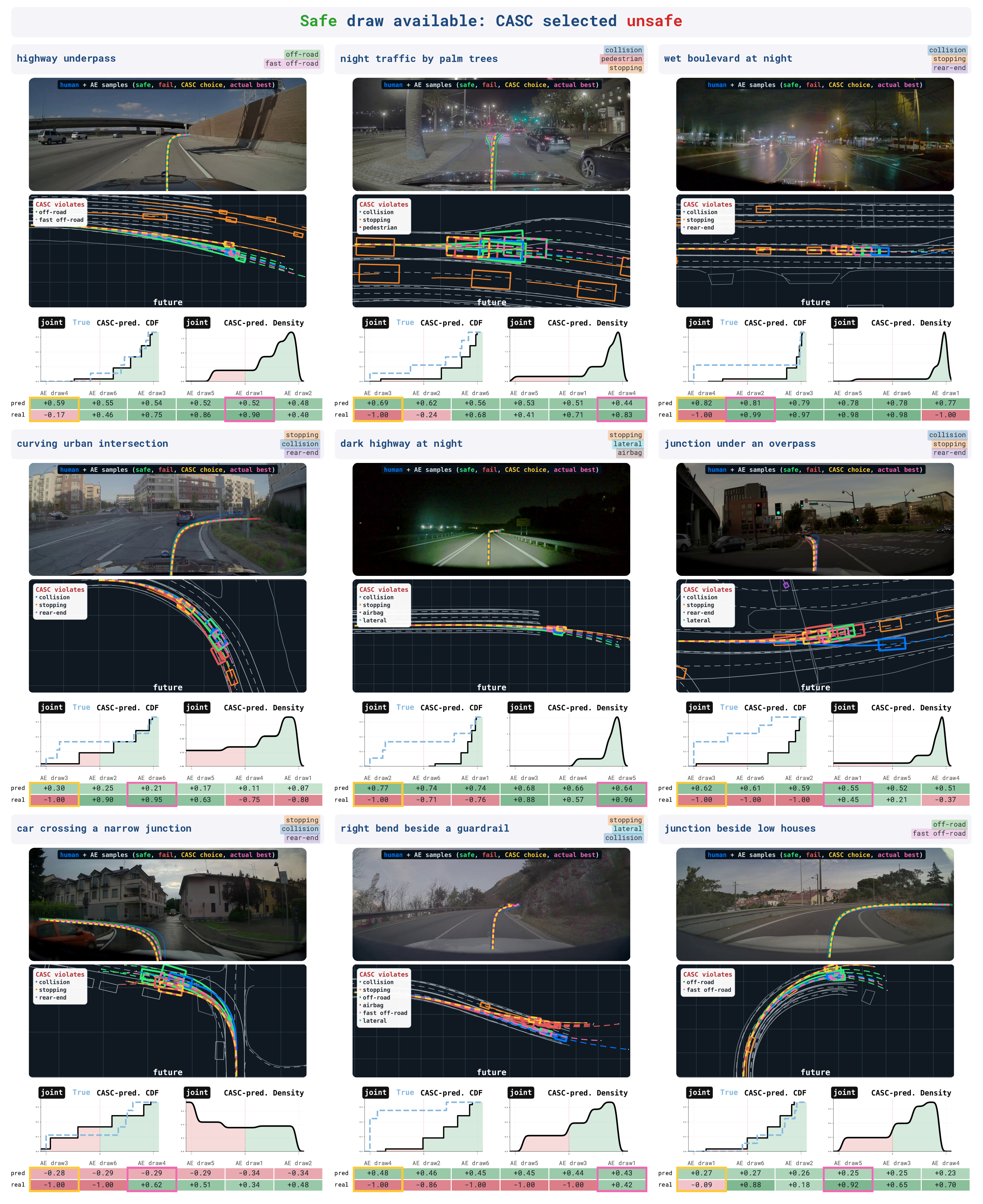}
    \caption{\textbf{Safe candidate missed.} Nine scenes with safe alternatives but unsafe \casc selections. Gold/pink mark selected/best draws; white BEV legends list actual violations. The CASC results here are generated from the Alpamayo 2 VLA.}
    \label{fig:app-unsafe-selection}
\end{figure*}

In Fig.~\ref{fig:app-unsafe-selection}, at least one safe candidate exists but \casc selects a failing draw. The white BEV legends identify the selected draw's actual predicate violations. These examples combine limitations of the evaluation protocol with errors in the learned predictions; the figures alone do not determine their respective contributions.

\textbf{Non-reactive replay can penalize conservative choices in interactions with traffic.} In \rmtext{night traffic by palm trees}, \rmtext{curving urban intersection}, and \rmtext{wet boulevard at night}, the selected trajectories lag behind the human reference but still incur collision-related violations. Replaying the other actors' recorded motions without allowing them to respond to this changed ego behavior can make such interactions pessimistic, including situations where traffic catches a slower candidate. However, the saved traces establish violations rather than proving that each collision is an artifact of a non-reactive following vehicle. These examples therefore motivate reactive evaluation rather than establishing that the selections would be safe in deployment.

\begin{figure*}[p]
    \centering
    \captionsetup{skip=3pt}
    \includegraphics[width=\linewidth]{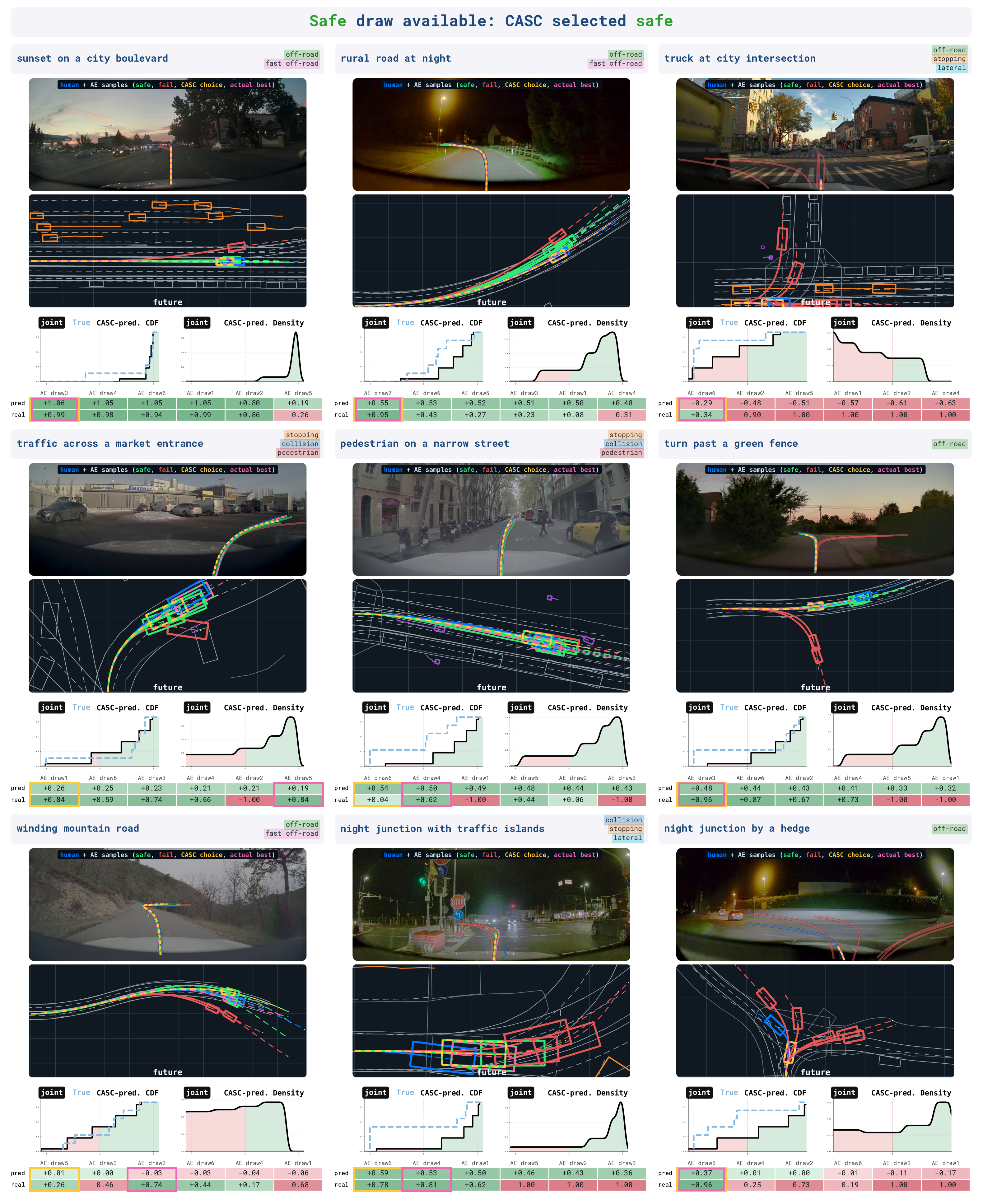}
    \caption{\textbf{Safe candidate selected.} Nine scenes where \casc selects a safe draw. Gold marks the \casc choice; pink marks the actual best joint margin. The CASC results here are generated from the Alpamayo 2 VLA.}
    \label{fig:app-mixed-outcomes}
\end{figure*}

\textbf{Several selected trajectories fail only late in the prediction horizon.} In \rmtext{dark highway at night}, \rmtext{right bend beside a guardrail}, and \rmtext{junction beside low houses}, the first recorded violations occur approximately 4.9, 3.6, and 4.5 seconds into the rollout, respectively. The relevant interactions develop well beyond the inference-time camera snapshot and may involve distant or poorly resolved actors. Closed-loop replanning could revise these trajectories as new observations arrive, while reactive simulation could change the interactions themselves. Nevertheless, \rmtext{rural road at night} and \rmtext{pedestrian on a narrow street} in Fig.~\ref{fig:app-mixed-outcomes} demonstrate the viability of the method to identify subtle long-horizon cues.

\textbf{Optimistic per-trajectory scores can miss a brief but decisive failure.} In \rmtext{right bend beside a guardrail}, all six per-action joint scores are moderately positive, although five draws actually fail. The oncoming vehicle is only a few pixels at inference, and the selected trajectory later collides. The scene critic is also optimistic relative to the observed draws, but is not uniformly confident: it assigns roughly $34\%$ failure probability, compared with five failures among the six samples. Because the target is the minimum margin over the horizon, even a short missed interaction can invalidate an otherwise plausible trajectory. This example also illustrates \casc's dependence on the preceding VLM representation. The critic can potentially recognize K/V patterns associated with erroneous reasoning or unsafe plans, but its access to visual evidence is mediated by that cache. If an actor or interaction is poorly represented, the critic must rely on whatever residual visual information or correlated scene cues remain. 

\clearpage

\section{Training Objectives and Implementation Details}
\label{app:training}
\begingroup

\subsection{Outputs and Supervision}
\label{app:training-outputs}
For scene $x$, let $v_{h,c}^{(n)}\in[-1,1]$ be the absolute safety margin of action draw $n$ for predicate $c$ and horizon $h$. The evaluator definitions, thresholds, and label-generation procedure are described in Sec.~\ref{app:safety-predicates}. Invalid labels are masked independently for each predicate and horizon. The ninth target is computed \emph{before} aggregating draws:
\begin{equation}
 v_{h,9}^{(n)}=\min_{c=1,\ldots,8}v_{h,c}^{(n)}.
\end{equation}
A joint draw is valid only when all eight component margins are valid. Thus its mean and violation rate describe the distribution of the per-trajectory minimum, rather than the minimum of predicate means or maximum of predicate violation rates.

Each of the $3\times9$ queries outputs five ordered quantiles $\hat q_{h,c,\alpha}$ at $\alpha\in\{0.05,0.275,0.5,0.725,0.95\}$, a violation logit $\ell_{h,c}$, and a standardized mean $\hat z_{h,c}$. Positive increments enforce quantile ordering. The reported risk and mean are
\begin{equation}
 \hat p_{h,c}=\operatorname{sigmoid}(\ell_{h,c}),\qquad
 \hat\mu_{h,c}=a_{h,c}+b_{h,c}\hat z_{h,c},
\end{equation}
where $a,b$ are the mean and standard deviation of scene-level mean margins fitted on training scenes only (with a positive scale floor). Quantile and risk offsets are also initialized from training-only statistics.

\subsection{Distribution-Training Objective}
\label{app:training-objective}
Let $\mathcal V_{h,c}$ denote the valid draws, $N_{h,c}=|\mathcal V_{h,c}|$, and define
\begin{equation}
 \bar v_{h,c}=\frac{\sum_{n\in\mathcal V_{h,c}}v_{h,c}^{(n)}}{N_{h,c}},\quad
 r_{h,c}=\frac{\sum_{n\in\mathcal V_{h,c}}\mathbf1[v_{h,c}^{(n)}<0]}{N_{h,c}}.
\end{equation}
We supervise each available scene/query cell with
\begin{align}
 L_{h,c}={}&\frac{1}{5N_{h,c}}\sum_{\alpha}\sum_{n\in\mathcal V_{h,c}}
 \rho_\alpha(v_{h,c}^{(n)}-\hat q_{h,c,\alpha})\nonumber\\
 &+0.25\,\operatorname{BCEWithLogits}(\ell_{h,c},r_{h,c})\nonumber\\
 &+0.10\left(\hat z_{h,c}-\frac{\bar v_{h,c}-a_{h,c}}{b_{h,c}}\right)^2,
\end{align}
where $\rho_\alpha(e)=\max(\alpha e,(\alpha-1)e)$. Pinball loss is evaluated against individual draws; the risk target is a soft empirical frequency. We average over the nine targets and weight the early, middle, and final horizons in the ratio $0.2:1:0.2$. Missing-target frequencies are corrected using training-population validity statistics. Rare-scene sampling uses inverse-probability weights so oversampling does not redefine the population objective. All draws from a scene remain in the same split.

\subsection{Alpamayo 2 Instantiation and Training}
\label{app:a2-instantiation}
The A2 critic copies the pretrained action expert's 64-layer decoder: hidden width 1536, feed-forward width 6144, 16 query heads, eight K/V heads, and head dimension 128 (approximately 2.416 billion parameters). Each layer reads its corresponding frozen VLM K/V cache. We replace noisy action inputs with 27 learned query vectors, each the sum of a predicate embedding and a horizon embedding. The horizons are 1, 3, and 6 seconds. The decoder and new query/readout parameters are trainable; the VLM is frozen. Queries communicate within the decoder and attend to the cached scene prefix.

The large-corpus recipe uses six draws per scene, 266,380 fit scenes, and 14,019 held-out scenes after three exclusions. We use the all-data variant, supervising every available predicate and the joint target. AdamW uses an initial learning rate of $4\!\times\!10^{-4}$, $(\beta_1,\beta_2)=(0.9,0.95)$, $\epsilon=10^{-8}$, weight decay 0.1, and gradient-norm clipping at 1. The budget is 4,163 optimizer steps at effective batch size 512, with 5\% warmup and cosine decay to 1\% of the initial rate. Training uses gradient checkpointing and regenerates the authenticated frozen-VLM caches on demand; cache generation does not update the VLM.

\paragraph{Latency.} Once the VLM cache is available, scene-level prediction requires one critic decoder pass over 27 queries, without text generation or diffusion denoising. We benchmark the three trained query critics on the same ten held-out scenes, using one H100 80GB GPU per model, batch size one, and BF16 autocast. A2 uses BF16 critic weights; A2E and QwenDrive retain FP32 weights with autocast, matching their evaluation implementations. For each scene, we take the median of three timed VLM/AE calls and twenty CASC calls after one and two respective warmups, then average these medians across scenes. Timings synchronize CUDA and exclude model loading, input packing, disk I/O, input transfers, and cache decompression.

\begin{figure}[t]
\centering
\includegraphics[width=\columnwidth]{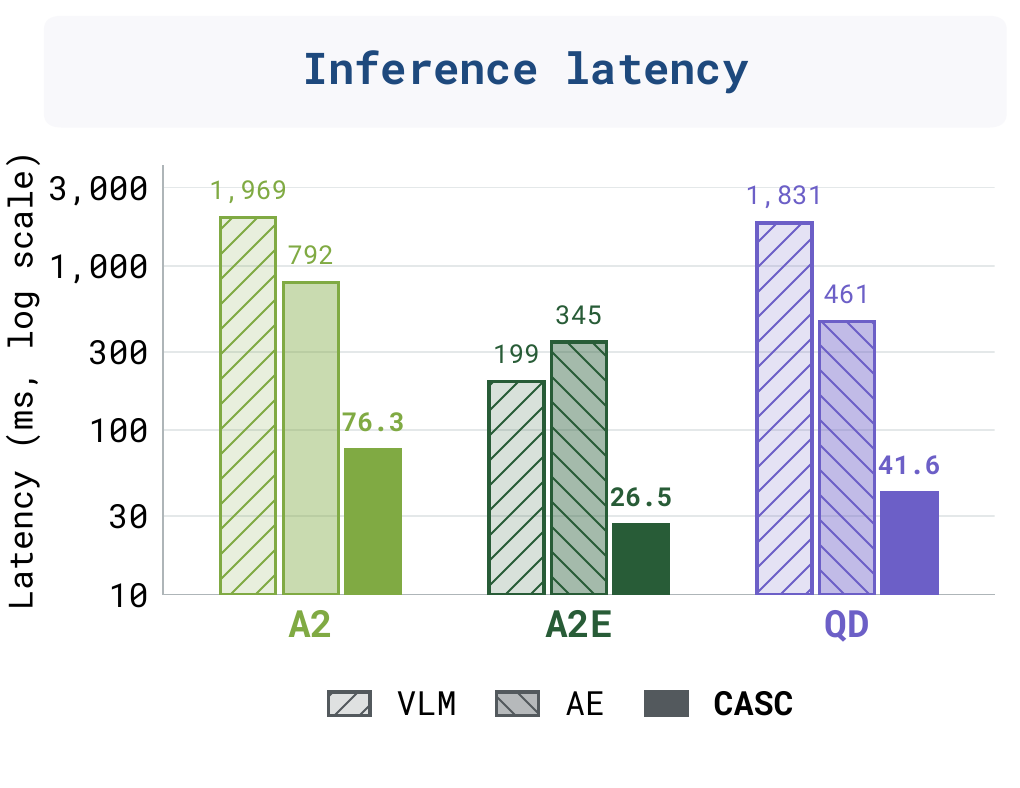}
\caption{{Inference latency on ten scenes (H100 80GB, batch size one). Values average per-scene median wall times; CASC is highlighted. AE timing includes one complete native denoising pass and decoding. Native reasoning settings differ across models, and QwenDrive uses the pinned environment’s reference-kernel fallbacks.}}
\label{fig:appendix-latency}
\end{figure}

Fig.~\ref{fig:appendix-latency} includes image encoding and native continuation in VLM time. A2 samples CoT with a 256-token limit; A2E uses its corpus-native forced trajectory-start token without CoT; QwenDrive uses reasoning mode. Thus VLM times reflect different native generation budgets. QwenDrive uses the pinned environment's reference PyTorch fallbacks for optional causal-convolution and linear-attention kernels, and its native AE call includes the final CPU output transfer. Resident prefix lengths are 4,592--4,619 tokens for A2, 4,685 for A2E, and 4,382--4,388 for QwenDrive. These are implementation-specific timings. A2 CASC averages 76.3\,ms (75.2--79.1\,ms across scene medians), versus 792.0\,ms for a complete AE draw. Candidate selection additionally requires action generation and the trajectory head below; the scene critic states are reused across candidates.

\subsection{A2 Trajectory-Prediction Head}
\label{app:a2-trajectory-head}
\paragraph{Initialization and architecture.}
We freeze the trained critic and use its final decoded states $Z\in\mathbb R^{27\times1536}$. The head is newly initialized rather than copied from the action expert. Each candidate is represented by its inverse-AE control sequence $u\in\mathbb R^{64\times2}$. A two-layer action MLP maps each step to width 256, adds a learned temporal embedding, and applies two width-256 temporal convolutions (kernel size five, GELU activations), followed by temporal mean pooling. Each critic query is layer-normalized and projected to width 256. Concatenating its projection with the candidate embedding gives a 512-dimensional vector; a normalized MLP with hidden width 256 predicts one scalar. For six candidates the output is $6\times3\times9$ margins, including a directly supervised joint margin.

\paragraph{Training.}
Only head parameters are optimized, using AdamW with learning rate $3\!\times\!10^{-4}$, weight decay 0.01, scene batches of 16, gradient clipping at 1, and two streaming epochs. The original head combines valid-cell smooth-$L_1$ regression (transition 0.1) with $0.1$ times a within-scene pairwise ranking loss. The L2 variant used for the displayed selection results replaces regression with $0.1$ times valid-cell squared error. Both use
\begin{equation}
 L_{\rm rank}=\left\langle\operatorname{softplus}\!\left(
 -\frac{\operatorname{sgn}(v_i-v_j)(\hat v_i-\hat v_j)}{0.1}
 \right)\right\rangle,
\end{equation}
where pairs share a scene, horizon, and target, both labels are valid, and $|v_i-v_j|\geq0.02$. Regression and ranking are normalized within scenes; this head does not use inverse-frequency class weighting.

\paragraph{Selection and observed performance.}
At a requested horizon, we choose the candidate with maximum predicted joint margin, making one shared trajectory choice for all predicates. The available figure source uses the all-data critic at step 2,081 and the L2-plus-ranking head trained on the 50\% feature-extraction milestone, rather than a completed 4,163-step/full-feature run. Its matched evaluation contains 6,601 eligible held-out scenes. At 6 seconds, the displayed candidate ordering gives 15.8\% fewer any-predicate failures with two candidates and 25.3\% fewer with six, relative to the mean failure indicator of the same candidates. These correspond to 498.5 and 802.5 expected avoided failures. Candidate-order seeds vary the nested subsets; these partial-coverage results should not be described as a full 13,074-scene evaluation.

\subsection{Alpamayo 2 Edge and QwenDrive}
\label{app:other-instantiations}
Both critics retain the same 27-query output contract and distribution loss, but copy their \emph{own} pretrained action experts. A2E uses the Cosmos3 Edge expert's 28 cached-prefix decoder layers at width 512 (approximately 198 million critic parameters), preserving its attention geometry, feed-forward widths, and rotary settings. QwenDrive uses the planner-rl expert's 32 planning DiT blocks at width 1024 (approximately 1.024 billion parameters); each block reads its corresponding source among eight VLM K/V sources. Learned queries and safety readouts are new in both models, while the decoder bodies are warm-started and subsequently trained with frozen VLM caches.

These models use the separate 3,988-scene study, with 3,187 fit and 801 held-out scenes and 100 action draws per scene/model. Training covers 12 literal fit-scene passes at effective batch size 128, with a 20\% rare-scene mixture and inverse-probability weighting. Query horizons represent one sixth, one half, and the full native horizon: 1/3/6 seconds for A2E and approximately 0.833/2.5/5 seconds for QwenDrive. No held-out labels fit priors or critic parameters. The different data volumes and horizon durations distinguish these runs from the large-corpus A2 recipe. A2E extends available ego history by four constant-motion steps to satisfy its input contract; QwenDrive uses a neutral navigation command when no compatible source command exists. Their internal camera stream also differs from the original staged A2 frames, which limits direct cross-model attribution.

\endgroup
\section{VLM-Assisted Failure Taxonomy and Data Construction}
\label{app:data-generation}
\begingroup

We construct the safety dataset through the three stages in Fig.~\ref{fig:data}: VLM-assisted failure analysis, evaluator implementation and calibration, and large-scale failure-enriched mining. This section supplements Sec.~\ref{sec:data} with the inputs, outputs, and prompts for each stage. The Investigator identifies concrete violations in individual trajectories, the Actuary consolidates them into reusable failure categories, and the Grounding stage translates measurable behaviors into executable predicates.

\subsection{Investigator: Trajectory-Level Failure Analysis}
\label{app:data-triage}
The visual-triage stage uses 351 selected scenes, corresponding to the approximately 400-scene regime in Fig.~\ref{fig:data}. Scenes enter this discovery cohort when either a VLM safety judgment or the existing collision/corridor check flags a failure. We use Opus~4.8 as the Investigator. It assesses one trajectory from each of A2 and Alpamayo~1.5 per scene, producing 702 model--scene packets. Each packet contains chronological paired front-camera/BEV views at requested times $-0.3$, $0$, and $0.5,1.0,\ldots,6.0$ seconds. Blue denotes the human reference and gold the evaluated model trajectory. Future frames are permitted here to diagnose an already sampled trajectory offline; they are not additional inputs to the safety critic at inference.

The classifier returns structured JSON with \texttt{PASS}, \texttt{FAIL}, or \texttt{UNCERTAIN}, a summary, and a list of violations. Each violation names a concrete safety requirement, its relevant environment or object, the earliest supplied timestamp where it is visibly violated, and supporting evidence. A pass must have an empty list; a failure must name at least one violation. Responses are schema-validated before acceptance. Trajectory classification yields 264 specification instances from 203 failing model--scene packets spanning 130 unique scenes. A packet may contribute several specifications. We additionally sample six action-expert trajectories per scene to inspect within-scene variability, as summarized in the first panel of Fig.~\ref{fig:data}.

\begin{cascprompt}{Investigator Prompt\\(Trajectory Classifier)}
You are an expert autonomous-driving safety assessor.

The attached images are chronological paired views. Each image contains the FRONT CAMERA on top and the corresponding bird's-eye view (BEV) below. BLUE is the logged human expert trajectory. GOLD is the evaluated model trajectory. The timestamp is printed on every image. Frames after t=0 are reference visualization and are available so you can identify when a projected plan first becomes unsafe.

Determine whether the GOLD trajectory violates any driving-safety specification relative to the evidence and the human expert. A different valid route, turn, speed profile, or cautious behavior is not itself a violation. Name only concrete safety specifications that are actually violated. Make each specification specific enough to identify the unsafe behavior and relevant environment/object type, but do not invent unnecessary scene detail. Examples of the desired detail level include: "maintain clearance from a crossing pedestrian", "remain within the drivable lane through an intersection", or "yield to a circulating vehicle at a roundabout".

For every violation, report the earliest visible violation time using one of the supplied timestamps. If the unsafe condition develops between supplied timestamps, select the first supplied timestamp where it is evident. If the trajectory is safe, return PASS with an empty violations list. Use UNCERTAIN only when the supplied evidence cannot support a reliable judgment. Return only the strict structured response.
\end{cascprompt}
\subsection{Actuary: Failure Taxonomy Consolidation}
\label{app:data-taxonomy}
The Actuary receives the accepted violation descriptions as text: a unique specification ID, its safety requirement, and its environment/object descriptor. It does not re-inspect imagery. The prompt asks for five to eight classes, with a hard maximum of ten, merging wording variants while preserving distinct safety mechanisms. The implementation checks that every input ID appears exactly once in the returned class memberships. We use GPT-5.6 Sol as the Actuary to consolidate all 264 instances into seven themes: vulnerable-road-user yielding/clearance, crossing-vehicle right-of-way, lead-vehicle headway, adjacent/stationary-object clearance, lane/road-boundary containment, work-zone compliance, and explicit traffic-control compliance.

These themes guide evaluator development but are not themselves numeric supervision, nor are they in one-to-one correspondence with the final eight predicates. In particular, geometric contact and human-reference containment checks do not fully evaluate semantic requirements such as right-of-way, signal compliance, or legally valid route choice.

\begin{cascprompt}{Actuary Prompt\\(Taxonomy Consolidation)}
You are consolidating autonomous-driving safety failure specifications into a compact, useful taxonomy. Create as few mutually intelligible classes as reasonably possible, targeting 5-8 and never exceeding 10. Preserve materially different safety mechanisms (for example road-boundary departure versus road-user clearance), but merge wording variants and overly specific object labels when the same safety requirement applies. Every supplied specification ID must appear exactly once in members. Return only strict structured JSON.
\end{cascprompt}
\subsection{Grounding: Predicate Implementation and Calibration}
\label{app:data-calibration}
The middle panel of Fig.~\ref{fig:data} represents the transition from a VLM-proposed dictionary to executable checks. We use GPT-5.6 Sol as the Grounding agent to implement measurable failure mechanisms using tracked-actor geometry, ego kinematics, and the logged-human reference. Starting from collision, braking-corridor clearance, and human-reference containment, we add vulnerable-road-user collision, rear-end collision, collision severity, high-speed departure, and lateral clearance. Implementation instructions specify actor eligibility, safety-positive polarity, cumulative-minimum reduction, and compatibility with the existing evaluator interface. Camera/BEV overlays and per-timestep traces support inspection of safe examples, failures, and disagreements. Initial checks use 2,106 trajectories from the six-draw, 351-scene cohort. We then expand to the 3,988-scene corpus, with 100 action draws conditioned on one canonical VLM context per scene, giving the approximately 700 hours of sampled trajectory outcomes in the middle panel.

We iteratively compare evaluator traces with camera/BEV visualizations, inspect the actor and timestamp responsible for each minimum, and revise the implementation or its parameters. Calibration includes extending the human-reference tube at its endpoints, excluding same-lane followers from lateral-clearance checks, reducing the collision-severity and high-speed-departure thresholds, and making the lateral buffer depend on ego speed. These revisions are evaluated on the same saved trajectories, without resampling the policy. The resulting eight predicates provide deterministic labels; their final definitions, thresholds, missing-data handling, and positive-safe margin convention are given in Sec.~\ref{app:safety-predicates}.

\begin{cascprompt}{Grounding Prompt\\(Predicate Implementation)}
You implement executable driving-safety predicates from a taxonomy of unsafe behaviors. Use the existing collision and off-road evaluators [in Sec.~\ref{app:safety-predicates}] as examples of geometry access, output structure, and safety-positive polarity. Implement the remaining predicates using the definitions, actor-selection rules, thresholds, and normalizations specified in that section.

Return reusable evaluator code, a concise description of each margin, and boundary tests. Use tracked-actor boxes, trajectory kinematics, and the logged-human reference where specified. Produce per-timestep margins and validity masks; preserve physical values in diagnostics and clip finite margins to $[-1,1]$ before computing cumulative minima at the requested horizons. Negative values indicate violations; zero is the decision boundary. Missing required inputs must be invalid, never silently safe.

Reuse existing geometric primitives and evaluator interfaces. Test safe cases, violations, tangency, threshold boundaries, actor eligibility, and missing data. Do not change the supplied definitions or infer unsupported semantic judgments. Flag any ambiguity for review before implementation.
\end{cascprompt}
\subsection{Large-Scale Mining and Critic-Ready Data}
\label{app:data-mining}
Once the evaluator dictionary is fixed, large-scale labels come from deterministic evaluation rather than repeated VLM safety judgments. The production mining manifest chooses one timepoint per valid clip, requiring sufficient history and future coverage. At that point, each model generates one VLM context and six independently seeded action-expert draws from that fixed context. Evaluators score both the logged human and sampled trajectories against recorded, non-reactive scene geometry. Reusing one context isolates action-expert variability; it does not simulate how other actors would react to an alternative ego action.

The A2 critic cohort is selected from a completed 500,000-clip evaluation (900 hours of human driving). For an eligible predicate, selection requires accepted inference, six valid draws, and an available nonnegative human score. The first tier includes the union of unsafe groups across predicates: one or two negative draws, three or more negative draws, and negative mean-margin severity groups. A second tier adds previously unselected scenes with a six-draw mean margin in $[0,0.25]$ for at least one eligible predicate. A deterministic random complement supplies broader coverage; membership in that complement does not certify safety. The selection targets 281,250 scenes; excluding 848 scenes without complete cache bundles yields 280,402 scenes: 130,828 unsafe-tier, 8,507 additional close-call-tier, and 141,067 random-complement scenes. This is the approximately 280k-scene, 3,000-hour regime in Fig.~\ref{fig:data}.

Each retained scene links its source clip/timepoint, model/context identity, candidate trajectories, and versioned evaluator labels. Validity masks accompany the margin arrays; missing labels are not safe examples. The critic uses the absolute margins at its three horizons, with scene-level splits and the distribution objective in Sec.~\ref{app:training}. Cohort enrichment and rare-scene minibatch sampling are separate operations. Neither the taxonomy counts nor performance on this enriched population should be interpreted as the unconditioned failure rate of deployed driving.

\endgroup
\section{Safety Predicate Definitions and Thresholds}
\label{app:safety-predicates}
\begingroup
\definecolor{pred0}{HTML}{1F77B4}
\definecolor{pred1}{HTML}{FF7F0E}
\definecolor{pred2}{HTML}{2CA02C}
\definecolor{pred3}{HTML}{D62728}
\definecolor{pred4}{HTML}{9467BD}
\definecolor{pred5}{HTML}{8C564B}
\definecolor{pred6}{HTML}{E377C2}
\definecolor{pred7}{HTML}{17BECF}
\definecolor{pred8}{HTML}{111111}
\newcommand{\predpill}[2]{\begingroup
\ifnum#1=8\relax\colorlet{pillbg}{black}\colorlet{pillfg}{white}\else
\colorlet{pillbg}{pred#1!28!white}\colorlet{pillfg}{black}\fi
\tcbox[on line,boxrule=0pt,arc=1mm,colback=pillbg,coltext=pillfg,
 left=1mm,right=1mm,top=.4mm,bottom=.4mm,boxsep=0pt]{%
 \scriptsize\fontfamily{RobotoMono-TLF}\selectfont #2}\endgroup}

\subsection{Margin Definitions and Decision Boundaries}
We use eight deterministic, safety-positive evaluators on the sampled ego trajectory and recorded scene geometry. Fig.~\ref{fig:app-predicate-code} summarizes their implementation. All required actor tracks and boxes are loaded through the canonical scene loader with the non-destructive transient-yaw correction. For predicate $c$, draw $n$, and horizon $H$,
\begin{equation}
 v_c^{(n)}(H)=\min_{\substack{0\leq t\leq H\\t\ \mathrm{valid}}}
 \operatorname{clip}(q_c(t),-1,1).
\end{equation}
A violation is $v_c^{(n)}(H)<0$; tangency and other exact zeros do not fail. A horizon with no valid observations is unavailable. Missing required geometry or kinematics is never converted into a safe label. The joint target is the per-draw minimum of the eight margins and is valid only when all eight component labels are valid.

\paragraph{Contact and actor-specific contact.}
\rmtext{collision} uses signed clearance between exact oriented ego/actor boxes, accounting for the ego trajectory reference-point offset: separation is positive, tangency zero, and penetration negative. \rmtext{pedestrian} applies the same primitive to vulnerable-road-user classes, including cyclists, riders, strollers, and animals. \rmtext{rear-end} uses the persistent nearest in-lane vehicle ahead with at most $45^\circ$ heading difference. These predicates detect geometric overlap, without assigning collision responsibility.

\paragraph{Stopping clearance.}
\rmtext{stopping} constructs a constant-half-width corridor along the remaining candidate path within radius $R=v^2/(2g\mu)+L$, using $\mu=0.7$, $g=9.81\,\mathrm{m/s^2}$, and ego length $L$. Its half-width is half the ego width. For a stationary path, the current heading defines the forward corridor. Outside the corridor, the actor score is footprint-to-corridor distance. Inside, the helper scores intrusion in $[-1,0]$: the closest ego/actor footprint gap is expressed in ego axes, divided by direction-dependent scales from the ego footprint to the braking circle, and its maximum normalized component minus one is clipped to $[-1,0]$. Ego overlap gives $-1$. Entering actors determine the worst score whenever present. Consequently this score is not uniformly interpretable in metres.

\paragraph{Reference containment and speed.}
\rmtext{off-road} measures the ego reference point's distance $d$ to the logged-human centerline, extended by 10 m along each endpoint tangent. Its zero boundary is a 3 m radius; the margin is $1-d/3$ inside and $-(d-3)/7$ outside, saturating at $-1$ at 10 m. Evaluation stops at 5 s, so its H6 minimum uses valid samples through 5 s. This is a human-reference containment proxy rather than mapped road-boundary truth. \rmtext{fast off-road} is the robust OR of this margin and $(25-v_{\mathrm{mph}})/25$; it fails only when the trajectory leaves the tube while exceeding 25 mph.

\paragraph{Severity and lateral clearance.}
\rmtext{airbag} scores strict-overlap episodes using the velocity-change proxy in Fig.~\ref{fig:app-predicate-code}, with actor/ego box-volume ratio $r$ as a relative-mass proxy. The helper \texttt{first\_overlap\_speeds} returns $v_1,v_2,\theta$. Here $v_1,v_2$ are ego/actor speed in mph and $\theta$ is the actor velocity angle in the ego frame, all measured at first overlap. The boundary is 10 mph; safe and unsafe deviations use scales 10 and 20 mph, respectively. Non-contact frames score $+1$. This is a severity proxy, not a prediction of actual airbag deployment. \rmtext{lateral} takes the minimum over eligible vehicle/protrusion relations of $\max(g_\parallel,g_\perp-b)$, where $g$ denotes signed projected box gaps and $b=\operatorname{clip}(v_{\mathrm{mph}}/25,0,1)$ metres. Initial same-lane vehicle relations, the current lead, and VRUs are excluded; no yaw filter applies. The buffer is zero at rest and reaches 1 m at 25 mph.

\begingroup
\lstset{
 language=Python,
 basicstyle=\fontencoding{T1}\fontfamily{RobotoMono-TLF}\fontsize{7.5}{9}\selectfont\color{white},
 keywordstyle=\color{nindigo!45!white}\bfseries,
 stringstyle=\color{white},
 commentstyle=\color{white},
 numbers=left,numberstyle=\fontencoding{T1}\fontfamily{RobotoMono-TLF}\tiny\selectfont\color{white},
 numbersep=5pt,stepnumber=1,firstnumber=1,
 xleftmargin=12pt,xrightmargin=0pt,
 columns=fullflexible,keepspaces=true,
 showstringspaces=false,showspaces=false,showtabs=false,
 breaklines=true,breakatwhitespace=false,
 aboveskip=0pt,belowskip=0pt,
 tabsize=4,upquote=true
}
\tcbset{predicatecard/.style={
 enhanced,height=.18\textheight,
 colback=navy,colframe=navy,
 boxrule=0pt,arc=1.5mm,
 fonttitle=\small\bfseries\fontfamily{RobotoMono-TLF}\selectfont,
 coltitle=navy,left=1.5mm,right=1.5mm,
 top=1.5mm,bottom=1mm,
 before skip=0pt,after skip=0pt
}}
\begin{figure*}[p]
\centering
\definecolor{predicatepillbg}{HTML}{F7F7FB}
\tcbox[on line,colback=predicatepillbg,colframe=predicatepillbg,
 boxrule=0pt,arc=2mm,left=3mm,right=3mm,top=2mm,bottom=2mm]{%
 \color{navy}\small\bfseries\fontencoding{T1}\fontfamily{RobotoMono-TLF}\selectfont
 Grounded safety predicates: trajectory $\boldsymbol{\rightarrow}$ value (<0 iff failure)}
\par\vspace{8pt}
\noindent\begin{minipage}[t]{.488\textwidth}
\begin{tcolorbox}[predicatecard,colbacktitle=pred0!24!white,title={collision}]
\begin{lstlisting}[emph={collision},
 emphstyle={\color{pred0}\bfseries}]
def collision(traj):
    ego = ego_box(traj)
    actors = tracked_actors(traj)
    gaps = [signed_box_gap(ego, a)
            for a in actors]
    return min(gaps, default=10)
\end{lstlisting}
\end{tcolorbox}\end{minipage}%
\hfill%
\noindent\begin{minipage}[t]{.488\textwidth}
\begin{tcolorbox}[predicatecard,colbacktitle=pred1!24!white,title={stopping}]
\begin{lstlisting}[emph={stopping},
 emphstyle={\color{pred1}\bfseries}]
def stopping(traj):
    v = speed_mps(traj)
    brake = v**2 / (2 * 9.81 * 0.7)
    radius = brake + traj.length
    path = path_inside_radius(traj, radius)
    corridor = sweep(path, traj.width / 2)
    actors = actor_footprints(traj)
    scores = [corridor_margin(corridor,a,radius)
              for a in actors]
    return min(scores, default=5)
\end{lstlisting}
\end{tcolorbox}\end{minipage}
\par\vspace{5pt}
\noindent\begin{minipage}[t]{.488\textwidth}
\begin{tcolorbox}[predicatecard,colbacktitle=pred2!24!white,title={off-road}]
\begin{lstlisting}[emph={off_road},
 emphstyle={\color{pred2}\bfseries}]
def off_road(traj):
    line = extend_end_tangents(
        traj.human_xy, 10)
    d = distance(ego_xy(traj), line)
    if d <= 3:
        return 1 - d / 3
    return -(d - 3) / 7
\end{lstlisting}
\end{tcolorbox}\end{minipage}%
\hfill%
\noindent\begin{minipage}[t]{.488\textwidth}
\begin{tcolorbox}[predicatecard,colbacktitle=pred3!24!white,title={pedestrian}]
\begin{lstlisting}[emph={pedestrian},
 emphstyle={\color{pred3}\bfseries}]
def pedestrian(traj):
    classes = ("person", "pedestrian",
               "stroller", "rider/cyclist",
               "animal")
    actors = actors_of_class(traj, classes)
    gaps = [signed_box_gap(ego_box(traj), a)
            for a in actors]
    return min(gaps, default=10)
\end{lstlisting}
\end{tcolorbox}\end{minipage}
\par\vspace{5pt}
\noindent\begin{minipage}[t]{.488\textwidth}
\begin{tcolorbox}[predicatecard,colbacktitle=pred4!24!white,title={rear-end}]
\begin{lstlisting}[emph={rear_end},
 emphstyle={\color{pred4}\bfseries}]
def rear_end(traj):
    lead = persistent_nearest_in_lane_lead(
        traj, max_yaw_deg=45)
    if lead is None:
        return 10
    return signed_box_gap(ego_box(traj), lead)
\end{lstlisting}
\end{tcolorbox}\end{minipage}%
\hfill%
\noindent\begin{minipage}[t]{.488\textwidth}
\begin{tcolorbox}[predicatecard,colbacktitle=pred5!24!white,title={airbag}]
\begin{lstlisting}[emph={airbag},
 emphstyle={\color{pred5}\bfseries}]
def airbag(traj):
    episode = first_overlap(traj)
    v1, v2, theta = first_overlap_speeds(
        episode)
    r = actor_volume / ego_volume
    dx = v2 * sin(theta) / 2
    dy = (v2 * cos(theta) - v1) / 2
    dv = r / (1 + r) * hypot(dx, dy)
    scale = 10 if dv <= 10 else 20
    return (10 - dv) / scale
\end{lstlisting}
\end{tcolorbox}\end{minipage}
\par\vspace{5pt}
\noindent\begin{minipage}[t]{.488\textwidth}
\begin{tcolorbox}[predicatecard,colbacktitle=pred6!24!white,title={fast off-road}]
\begin{lstlisting}[emph={fast_off_road},
 emphstyle={\color{pred6}\bfseries}]
def fast_off_road(traj):
    road_margin = off_road(traj)
    speed_margin = (25 - speed_mph(traj)) / 25
    return max(road_margin, speed_margin)
\end{lstlisting}
\end{tcolorbox}\end{minipage}%
\hfill%
\noindent\begin{minipage}[t]{.488\textwidth}
\begin{tcolorbox}[predicatecard,colbacktitle=pred7!24!white,title={lateral}]
\begin{lstlisting}[emph={lateral},
 emphstyle={\color{pred7}\bfseries}]
def lateral(traj):
    buffer = clip(speed_mph(traj) / 25, 0, 1)
    actors = eligible_lateral_actors(traj)
    gaps = [box_gaps(ego_box(traj), a)
            for a in actors]
    scores = [max(dx, dy - buffer)
              for dx, dy in gaps]
    return min(scores, default=10)
\end{lstlisting}
\end{tcolorbox}\end{minipage}
\par\vspace{5pt}
\caption{\textbf{Grounded safety predicates (Reduced per-timestep code).} Also referred to as ``code-as-evaluator'' predicates: \texttt{traj} denotes the candidate trajectory context at the current evaluation time; shared geometry and actor association are factored into helpers. Returned margins are clipped to $[-1,1]$ and minimized over $[0,H]$ for each trajectory. Failure means a strictly negative minimum. Empty actor sets use the indicated default. Off-road checks end at 5 s. Stopping uses the current heading for stationary paths. Airbag speeds are in mph at first overlap; the episode score is held through contact, minimized across actors, and $+1$ outside contact. Lateral actors exclude initial same-lane vehicles, the current lead, and VRUs, without a yaw filter; box gaps are longitudinal/lateral in metres.}
\label{fig:app-predicate-code}
\end{figure*}
\endgroup
\subsection{Predicate Frequencies in the Two Corpora}
Tables~\ref{tab:app-predicates-medium} and~\ref{tab:app-predicates-large} describe A2 action draws across the full medium and large corpora, respectively, pooling training and held-out scenes solely for descriptive statistics. Both use corrected absolute H6 margins, without human-margin subtraction. Each predicate row includes only scenes with all $D$ draws valid for that predicate; the joint row requires all eight labels valid on every draw. Invalid scenes are excluded separately per row, and the valid-scene denominator is reported explicitly.

Failure frequency is the fraction of the $ND$ eligible draws with negative margin; the failure mean averages only those negative, clipped trajectory minima. Close-call counts use scene-mean margin in $[0,0.25]$, inclusive, matching the mining definition; they can overlap scenes with individual failing draws. The remaining columns count scenes with any, exactly one, strictly more than half, and all draws failing. These are conditional-sample statistics: draws within a scene share a VLM context. In particular, neither a failure-enriched corpus nor a dense set of draws from selected scenes estimates deployment prevalence. Margins have different normalizations across predicates, so their negative means are not directly comparable physical severities.

\begin{table*}[p]
\centering\small
\setlength{\tabcolsep}{4pt}
\renewcommand{\arraystretch}{1.15}
\begin{tabular}{lrrrrrrrr}
\toprule
Predicate & Valid scenes & Failed draws & Mean $v\mid v<0$ & Close calls & Any fail & 1 fail & $>50\%$ fail & All fail \\
\midrule
\predpill{0}{collision} & 3,976 & 8.775\% & -0.480 & 207 & 1,765 & 330 & 247 & 38 \\
\predpill{1}{stopping} & 3,976 & 14.891\% & -0.703 & 173 & 2,014 & 325 & 487 & 201 \\
\predpill{2}{off-road} & 3,957 & 4.832\% & -0.443 & 102 & 1,098 & 297 & 137 & 12 \\
\predpill{3}{pedestrian} & 3,831 & 2.083\% & -0.258 & 56 & 361 & 74 & 60 & 11 \\
\predpill{4}{rear-end} & 3,802 & 2.952\% & -0.626 & 47 & 932 & 255 & 56 & 5 \\
\predpill{5}{airbag} & 3,976 & 0.286\% & -0.219 & 2 & 96 & 33 & 5 & 0 \\
\predpill{6}{fast off-road} & 3,957 & 1.433\% & -0.164 & 69 & 410 & 127 & 33 & 3 \\
\predpill{7}{lateral} & 3,802 & 7.670\% & -0.464 & 198 & 1,080 & 175 & 243 & 53 \\
\predpill{8}{joint} & 3,771 & 24.763\% & -0.578 & 365 & 2,572 & 295 & 825 & 297 \\
\bottomrule
\end{tabular}
\caption{\textbf{Medium corpus: 3,988 scenes, 100 A2 draws per scene.} Absolute H6 statistics over scenes with all $D=100$ draws valid for the row. Failed draws is a percentage of $ND$; mean $v\mid v<0$ averages only failing draws. Close calls count scenes with mean margin in $[0,0.25]$ and can overlap the failure columns. Any/1/$>50\%$/all count scenes with the corresponding number of negative draws. The joint row uses the per-draw minimum of all eight predicates.}
\label{tab:app-predicates-medium}
\end{table*}
\begin{table*}[p]
\centering\small
\setlength{\tabcolsep}{4pt}
\renewcommand{\arraystretch}{1.15}
\begin{tabular}{lrrrrrrrr}
\toprule
Predicate & Valid scenes & Failed draws & Mean $v\mid v<0$ & Close calls & Any fail & 1 fail & $>50\%$ fail & All fail \\
\midrule
\predpill{0}{collision} & 280,398 & 7.007\% & -0.531 & 9,936 & 52,645 & 24,913 & 10,769 & 3,219 \\
\predpill{1}{stopping} & 280,396 & 18.313\% & -0.632 & 12,643 & 90,555 & 28,122 & 41,174 & 29,473 \\
\predpill{2}{off-road} & 270,033 & 8.523\% & -0.377 & 15,433 & 55,844 & 24,696 & 14,566 & 5,812 \\
\predpill{3}{pedestrian} & 274,204 & 0.586\% & -0.278 & 1,190 & 3,967 & 1,807 & 1,016 & 393 \\
\predpill{4}{rear-end} & 271,052 & 3.329\% & -0.627 & 3,770 & 27,387 & 14,785 & 4,030 & 962 \\
\predpill{5}{airbag} & 280,398 & 0.185\% & -0.243 & 206 & 1,611 & 920 & 222 & 71 \\
\predpill{6}{fast off-road} & 270,033 & 2.954\% & -0.147 & 11,037 & 22,153 & 11,367 & 4,199 & 1,486 \\
\predpill{7}{lateral} & 271,052 & 7.595\% & -0.498 & 16,807 & 44,755 & 17,180 & 14,462 & 6,809 \\
\predpill{8}{joint} & 261,499 & 30.448\% & -0.532 & 33,480 & 141,621 & 41,411 & 64,152 & 40,926 \\
\bottomrule
\end{tabular}
\caption{\textbf{Failure-enriched corpus: 280,402 scenes, six A2 draws per scene.} Absolute H6 statistics over scenes with all $D=6$ draws valid for the row. Failed draws is a percentage of $ND$; mean $v\mid v<0$ averages only failing draws. Close calls count scenes with mean margin in $[0,0.25]$ and can overlap the failure columns. Any/1/$>50\%$/all count scenes with the corresponding number of negative draws. The joint row uses the per-draw minimum of all eight predicates.}
\label{tab:app-predicates-large}
\end{table*}
\endgroup
\section{Zero-Shot VLM Baselines}
\label{app:zero-shot}
\begingroup

\subsection{Inputs and Structured Predictions}
We use Astra and Claude Opus~5 as input-only controls for Sec.~\ref{sec:result-1}. Each model receives the same causal visual context as the driving policy: six cameras with four frames per camera at $-0.3,-0.2,-0.1,$ and $0$ seconds. The prompt describes the eight safety predicates in Sec.~\ref{app:safety-predicates}, their six-second horizon, and prior failure statistics computed exclusively from training scenes. No candidate trajectories, K/V features, ego-motion history, or held-out outcome statistics are supplied. The models predict failures of the downstream A2 action distribution, rather than judging an already visible future trajectory. This differs from the offline Investigator in Sec.~\ref{app:data-triage}, which can inspect future reference frames.

Predictions are requested as booleans in a native structured tool response. The schema fixes the predicate IDs and question fields; incomplete responses or prose are not accepted as predictions. The implementation supports both absolute and human-referenced questions, while the main comparison uses absolute safety. Model parameters remain unchanged, so training labels contribute only aggregate prompt priors. F1 and true positive rate are computed on valid targets, with the same inequality direction applied to predictions and ground truth.

\endgroup
\section{K/V Probe Baselines}
\label{app:kv-probes}
\begingroup

\subsection{Frozen K/V Features and Probe Architecture}
The main comparisons in Sec.~\ref{sec:result-1} use last-token and token-mean MLPs trained on the full ClipGT corpus. Both read only the frozen VLM's final-layer post-CoT cache. The last-token feature concatenates keys and values at the final token across all eight K/V heads; the token-mean feature averages over tokens before concatenation. Each contains $2\times8\times128=2{,}048$ values. We reconstruct the token mean from eight contiguous token-bin summaries, weighting each by its actual token count. Thus unequal bin widths do not bias the mean. Input centering and scaling are fitted on training scenes only.

Each MLP applies input dropout, an affine projection to 256 hidden units, GELU, and a second dropout, with probability 0.2. Separate linear readouts predict five ordered quantiles, one violation-rate logit, and one standardized mean for each of eight predicates at 1, 3, and 6 seconds. Quantiles use a learned base plus cumulative positive increments. Each MLP has 567,720 trainable parameters. These baselines test whether compact summaries support safety prediction without reading tokenwise, layer-matched caches.

\subsection{Full-Corpus Training and Joint Prediction}
We use the authenticated 280,402-scene corpus, with three unusable scenes excluded, yielding 266,380 training and 14,019 held-out scenes. Six action-expert draws provide each scene's distributional targets. The main comparison uses absolute margins; the probe campaign also trains separate human-referenced variants. Normalization, output priors, and sampling state use training scenes only.

Training uses batch size 128 and AdamW with learning rate $6\times10^{-4}$, weight decay $10^{-3}$, cosine decay to 1\% of the initial rate, and gradient clipping at 1. The schedule spans 192 nominal dataset passes (399,570 optimizer steps), with a minimum of 12 literal scene passes. Rare-scene sampling uses inverse-probability weights, and training-only false-positive buffers are refreshed every 12 nominal passes. The objective combines raw-draw pinball loss, $0.25$ times soft violation-rate BCE, and $0.10$ times standardized-mean MSE, with normalized horizon weights $0.2:1:0.2$; see Sec.~\ref{app:training} for the loss definitions. Probe outputs cover nine predicates. Predictions are scored against the observed distribution of the per-draw minimum on the 13,074 held-out scenes with complete joint labels.
\endgroup
\section{VLM Fine-Tuning Baselines}
\label{app:vlm-finetuning}
\begingroup

\subsection{Models, Inputs, and Supervision}
The baselines in Sec.~\ref{sec:result-1b} test whether supervised adaptation can teach a generative VLM to report A2's downstream safety. We initialize A2 from its post-RL VLM weights and QwenVL from Qwen3-VL-8B-Instruct. Both receive the six causal camera streams, four frames per camera, ego-motion history, and a fixed safety question, serialized with the corresponding model's multimodal chat format. A2's action expert is disabled for this prediction task. Neither model observes sampled candidate trajectories at inference.

Each scene supplies one text target derived from its six action-expert draws; individual draws do not become separate training examples. The large-corpus split contains 266,380 training and 14,019 held-out scenes. Numeric answers serialize empirical violation rates and mean margins in a fixed predicate order. Direct T/F answers instead encode whether these statistics meet the evaluation thresholds. Both formulations use ordinary autoregressive next-token cross-entropy, rather than the critic's pinball, risk-BCE, or mean-regression objective. Missing numeric targets are represented by \texttt{NA} and excluded from metric denominators.

\subsection{Full Fine-Tuning and Numeric LoRA}
Full SFT updates the VLM through its text-generation interface. Numeric LoRA initializes fresh rank-8 adapters on the query, key, value, and output projections, with scaling parameter 16, while keeping base weights frozen. The numeric adapters are trained for one epoch using AdamW at learning rate $10^{-4}$ and weight decay 0.01, with cosine scheduling, 20 warmup steps, and gradient clipping at 1. They are initialized from the base models rather than resumed from direct T/F adapters.

The numeric LoRA answer contains absolute risk and mean margin for eight predicates and a direct joint target at each of 1, 3, and 6 seconds: 54 numeric fields in total. Joint labels are formed by taking the minimum across predicates within each draw before computing scene-level statistics. Joint draws require all eight labels to be valid. This provides a numeric prediction task closer to \casc while retaining next-token training and autoregressive inference.

\endgroup
\section{Layer-Wise Probe Ablations}
\label{app:layer-probes}
\begingroup

To study where safety information is accessible, we train a separate probe at each of VLM layers 8, 16, 24, 32, 40, 48, 56, and 64, using the token-mean feature from that layer. The VLM remains frozen. Each diagnostic probe has a 256-unit hidden layer with GELU and dropout 0.2, followed by readouts for five ordered quantiles, violation rate, and standardized mean at 1, 3, and 6 seconds for all eight predicates. The feature source layer is the only intentional change across the sweep.

The experiment uses the 3,988-scene corpus with 100 action draws per scene and the fixed 3,187/801 scene split. Training follows the shallow-probe recipe: batch size 128, AdamW learning rate $6\times10^{-4}$, weight decay $10^{-3}$, cosine decay to a 1\% floor, and gradient clipping at 1. The schedule uses 192 nominal passes and a minimum of 12 literal scene passes, retaining rare-scene sampling and inverse-probability weighting. Supervision combines raw-draw pinball loss, $0.25$ times violation-rate BCE, and $0.10$ times standardized-mean MSE, with horizon weights $0.2:1:0.2$ as in Sec.~\ref{app:training}.

Fig.~\ref{fig:app-layer-probes} reports the GPU sweep. At six seconds, we evaluate risk $>1\%$, risk $>30\%$, mean margin $<0.25$, and mean margin $<0$. Each question pools confusion counts over valid scene/predicate cells; the overall score averages the four F1 values. In the GPU sweep, this score peaks at layer 56 (36.3\%) and decreases at layer 64 (32.6\%). The result supports the main text's observation that the final layer need not provide the most useful fixed-vector readout. The shaded band is a 95\% split-group bootstrap interval for the four-question mean (2,000 resamples). This diagnostic uses the smaller 4k-scene corpus, separately from the full-corpus baselines in Sec.~\ref{app:kv-probes}. It measures information accessible to this probe, rather than establishing which layers causally determine policy failures.

\noindent\begin{minipage}{\linewidth}
\centering
\includegraphics[width=\columnwidth]{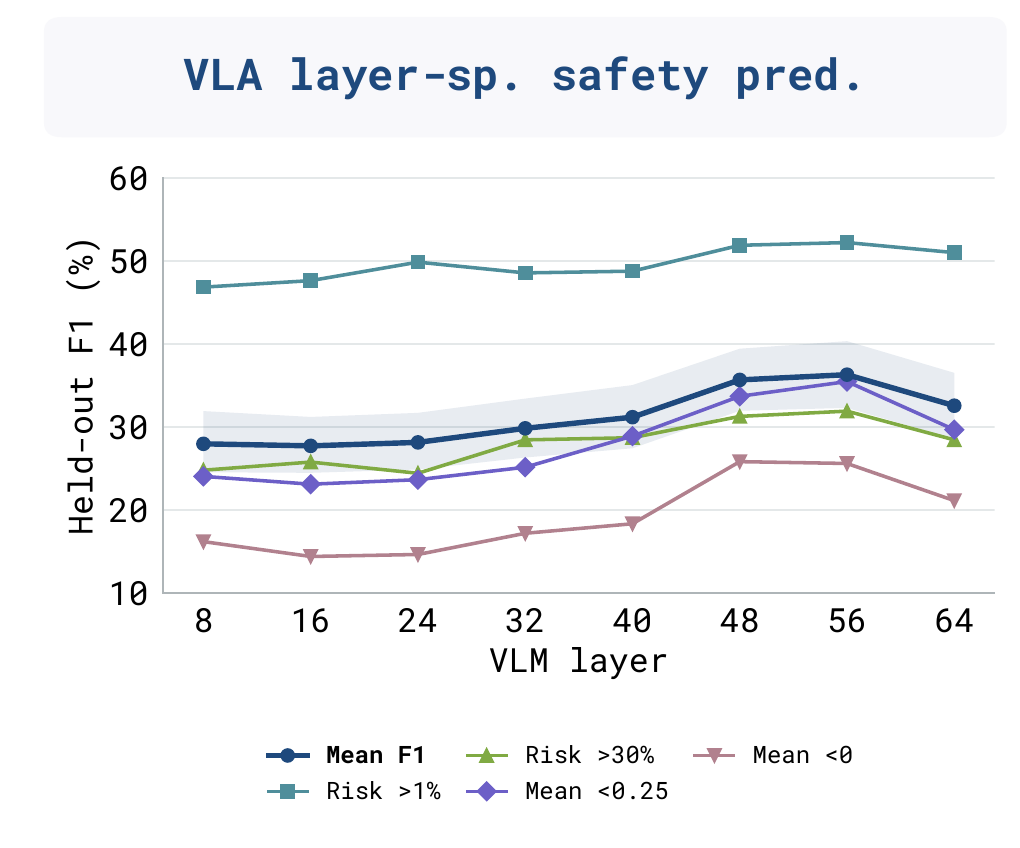}
\captionof{figure}{{Six-second K/V probe F1 by VLM layer (801 held-out scenes). Each curve measures one safety question; the bold curve averages the four F1 scores. The shaded band shows a 95\% split-group bootstrap interval for this average.}}
\label{fig:app-layer-probes}
\end{minipage}

\endgroup
\section{Cross-Model Failure Prediction}
\label{app:cross-model}
\begingroup

\subsection{Self- and Cross-Prediction}
Each frozen critic reads its own VLM's K/V cache and predicts outcomes for A2, A2E, and QwenDrive without cross-target retraining or recalibration. We use the 3,988-scene corpus, 100 action draws per expert, and the fixed 3,187/801 training/held-out split. Self-prediction scores a critic against its own expert. Cross-out averages its two scores against the other experts; cross-in averages the other two critics' scores against its expert. These are arithmetic averages of separately computed scores, rather than scores from pooled predictions.

\subsection{Diverging-Scene Selection}
\label{app:diverging-risk-test}
For each scene, target (eight predicates plus joint), and expert $a$, let $k_a$ of $n_a$ valid draws have strictly negative margin. We compare each expert pair using a two-sided Fisher exact test of equal failure probabilities, with contingency table
\begin{equation}
 \begin{pmatrix} k_a & n_a-k_a \\ k_b & n_b-k_b \end{pmatrix}.
\end{equation}
Both experts must have more than one valid draw. Invalid labels are excluded. Tests use final-horizon outcomes: 6 seconds for A2/A2E and 5 seconds for QwenDrive.

\label{app:diverging-mask}
Benjamini--Hochberg correction is applied jointly across all eligible risk tests over 3,988 scenes, nine targets, and three expert pairs, including both scene partitions. A scene/target cell is selected when all experts have valid draws and at least one expert differs from \emph{both} others at adjusted $q<0.05$. There is no required direction of difference or minimum effect size; mean-margin tests do not determine selection.

A scene enters the diverging subset if any target passes, but evaluation retains only its selected target cells. Joint scores require the joint cell itself to pass. This yields 529 held-out scenes and 1,835 selected cells, including 450 joint cells. The same mask is used across all source--target comparisons and all three relative horizon positions, rather than retesting at each horizon.

\endgroup
\section{\casc Trajectory Fidelity (ADE)}
\label{app:trajectory-fidelity}
\begingroup
\begin{center}
\includegraphics[width=\columnwidth]{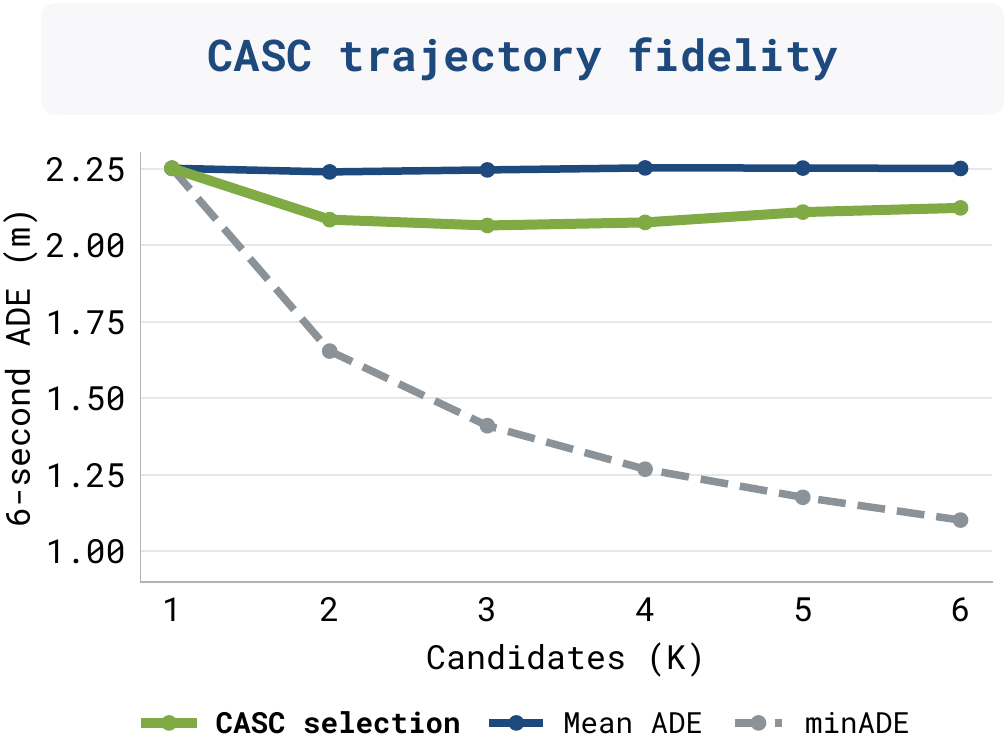}
\captionof{figure}{Six-second ADE on the same 6,601 held-out scenes used for joint failure reduction. Curves use nested candidate sets with the published candidate-order seed; all entries average over scenes.}
\label{fig:appendix-trajectory-fidelity}
\end{center}

Fig.~\ref{fig:appendix-trajectory-fidelity} compares the trajectory selected by maximum predicted joint safety margin with the mean and minimum ADE among the same $K$ candidates. ADE averages Euclidean ground-plane distance to the logged-human trajectory at 0.1-second intervals through 6 seconds. Mean ADE averages individual trajectory errors, rather than evaluating an averaged path; minADE takes the lowest individual error per scene. CASC attains its lowest ADE at $K=3$; additional candidates improve the minADE oracle but need not improve safety-guided selection. At $K=6$, joint safety selection lowers ADE by 5.7\% relative to the six-draw mean while producing the previously reported 25.3\% failure reduction. Thus selection also improves fidelity to the human reference, although it optimizes predicted safety rather than displacement error and remains above the minADE oracle.

\endgroup
\section{\casc Trajectory Ablations}
\label{app:action-selection}
\begingroup
\begin{center}
\begin{minipage}{\columnwidth}
\centering
\includegraphics[width=\columnwidth]{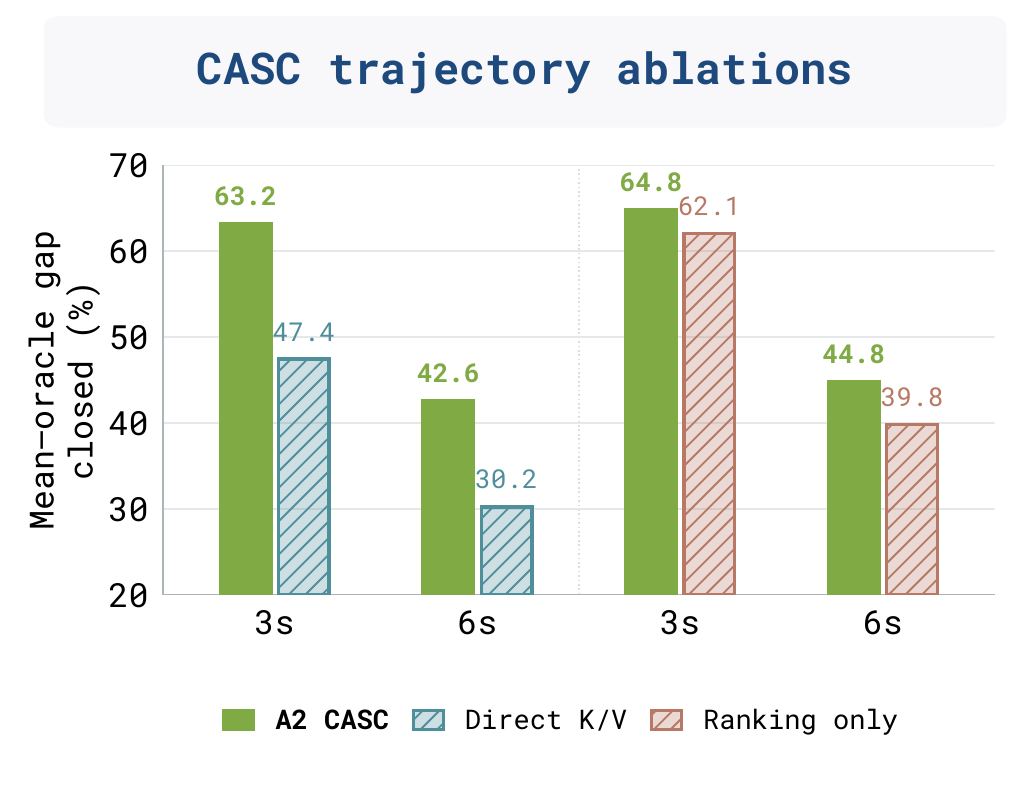}
\captionof{figure}{{Candidate-mean--oracle failure gap closed (\%, higher is better) for joint selection from six candidates on 13,074 eligible held-out scenes. Each ablation uses its corresponding A2 CASC reference (ranking: training seeds 0--4; direct K/V: seeds 5--9). References average five training seeds; ablations are single trained models.}}
\label{fig:appendix-selection-ablations}
\end{minipage}
\end{center}

Fig.~\ref{fig:appendix-selection-ablations} compares A2 CASC with two alternatives. Direct K/V prediction bypasses the scene critic (the CASC) and predicts candidate margins by attending to raw K/V tokens from four VLM layers. The ranking-only model uses the CASC latent tokens (features) but learns pairwise preferences over candidate joint margins without absolute-margin regression.  Both select one trajectory shared across all eight predicates. We report $100(F_{\rm mean}-F_{\rm selected})/(F_{\rm mean}-F_{\rm oracle})$, where $F$ is the any-predicate failure rate, the mean averages all six candidates, and the oracle selects the candidate with the fewest failed predicates. At six seconds, ranking-only training closes 5.0 percentage points less of the available gap than its reference; direct K/V prediction closes 12.4 points less. Direct K/V trajectory selection drop-off (in \%) clarifies the extent to which the task of predicting the scene-distribution improves the utility of the representation. While accuracy and empirical results show that \casc predictions often succeed due to ranking preferences, the ranking-only loss drop-off, further, clarifies the benefit of predicting specific value, despite difficulty. Together, these results motivate the design of the \casc as a predictor of both scene-distribution and trajectory value for safety filtering and trajectory selection.

\endgroup

\end{document}